\documentclass[10pt,twocolumn,letterpaper]{article}

\usepackage[pagenumbers]{cvpr} %

\usepackage{cuted} %

\usepackage{currfile} %

\usepackage{caption} %

\newcommand{\DSbase}{44.8}
\newcommand{\DStube}{44.1}
\newcommand{\RCbase}{80.5}
\newcommand{\RCtube}{83.3}

\newcommand{\Ebase}{28.4}
\newcommand{\Etube}{20.6}

\newcommand{\EbaseInt}{25.4}

\newcommand{\annOverBase}{5.5}

\newcommand{\tubeSaving}{27}
\newcommand{\tubeFull}{38}

\newcommand{\EmemBase}{32.7}

\newcommand{\memRatioBase}{0.21}

\newcommand{\baseBlock}{0.26}

\newcommand{\baseVeh}{1.58}

\newcommand{\EtTwo}{14.8}
\newcommand{\DSoff}{42.0}
\newcommand{\RCoff}{81.2}
\newcommand{\ISoff}{0.55}

\newcommand{\offBlock}{0.26}

\newcommand{\offVeh}{1.97}

\newcommand{\pairDS}{-0.7}
\newcommand{\pairDSLo}{-8.3}
\newcommand{\pairDSHi}{+7.1}
\newcommand{\pairDSLoOne}{-7.1}
\newcommand{\pairN}{108}

\newcommand{\pairRC}{+2.8}

\newcommand{\pairColl}{+0.14}
\newcommand{\pairCollLo}{-0.35}
\newcommand{\pairCollHi}{+0.68}

\newcommand{\pairOffDS}{+2.8}
\newcommand{\pairOffDSLo}{-5.0}
\newcommand{\pairOffDSHi}{+10.7}
\newcommand{\pairOffRC}{-0.7}

\newcommand{\pairOffN}{108}

\newcommand{\grFlipCrit}{48{,}797}
\newcommand{\grFlipCatch}{97.9}
\newcommand{\grFlipRunsAny}{103}
\newcommand{\grFlipTopFive}{18}
\newcommand{\grFlipEnc}{25{,}260}
\newcommand{\grFlipEncFirst}{97.5}
\newcommand{\grFlipNever}{501}
\newcommand{\grFlipNeverPct}{2.0}
\newcommand{\grFlipNeverThree}{25}
\newcommand{\grFlipNeverThreeRuns}{20}

\newcommand{\grMissNoDet}{14}
\newcommand{\grMissOut}{86}
\newcommand{\grMissOutNear}{31}
\newcommand{\grMissFast}{89}
\newcommand{\grRuns}{108}

\newcommand{\impAll}{213}
\newcommand{\impAllRule}{6}

\newcommand{\exDS}{44.5}
\newcommand{\exDSsd}{1.4}
\newcommand{\frDS}{44.8}
\newcommand{\frDSsd}{5.1}
\newcommand{\exRC}{89.2}
\newcommand{\frRC}{80.5}
\newcommand{\exDiff}{-0.3}
\newcommand{\exDiffLo}{-6.7}
\newcommand{\exDiffHi}{+6.1}
\newcommand{\exRCDiff}{+8.7}
\newcommand{\exRCDiffLo}{+2.8}
\newcommand{\exRCDiffHi}{+15.0}
\newcommand{\exISDiff}{-0.05}
\newcommand{\exISDiffLo}{-0.13}
\newcommand{\exISDiffHi}{+0.03}
\newcommand{\exSeedDS}{45.9, 44.6, 43.1}
\newcommand{\frSeedDS}{50.6, 43.4, 40.6}
\newcommand{\exVeh}{1.70}
\newcommand{\frVeh}{1.59}
\newcommand{\exStat}{0.10}
\newcommand{\frStat}{0.19}
\newcommand{\exBlock}{0.14}
\newcommand{\frBlock}{0.26}
\newcommand{\tTwoDS}{47.3}
\newcommand{\tTwoRC}{90.0}

\newcommand{\atTwoRC}{91.4}

\newcommand{\atTwoDiff}{-7.5}
\newcommand{\atTwoDiffLo}{-14.0}
\newcommand{\atTwoDiffHi}{-0.8}

\newcommand{\atTwoISDiff}{-0.09}
\newcommand{\atTwoISDiffLo}{-0.17}
\newcommand{\atTwoISDiffHi}{-0.02}
\newcommand{\atTwoCont}{38.8}
\newcommand{\atTwoContSeeds}{39.7, 38.6, 38.2}
\newcommand{\atTwoE}{10.7}
\newcommand{\atTwoEexit}{7.72}
\newcommand{\atTwoEcont}{7.70}
\newcommand{\atTwoSaving}{28}
\newcommand{\atTwoVeh}{2.10}
\newcommand{\tTwoVeh}{2.09}
\newcommand{\atTwoStat}{0.20}
\newcommand{\tTwoStat}{0.12}
\newcommand{\atTwoBlock}{0.12}
\newcommand{\tTwoBlock}{0.18}
\newcommand{\headTwoWp}{1.22}
\newcommand{\headTwoDrift}{6.5}
\newcommand{\headTwoBrake}{98.3}
\newcommand{\atTwoVsTfour}{-5.1}
\newcommand{\atTwoVsTfourLo}{-12.6}
\newcommand{\atTwoVsTfourHi}{+2.3}
\newcommand{\atTwoVsTube}{-4.4}
\newcommand{\atTwoVsTubeLo}{-11.7}
\newcommand{\atTwoVsTubeHi}{+3.2}
\newcommand{\tTwoVsTfour}{+2.4}
\newcommand{\tTwoVsTfourLo}{-4.6}
\newcommand{\tTwoVsTfourHi}{+9.7}

\newcommand{\lsAnnFourWp}{+11}

\newcommand{\lsAnnFourHeat}{$-$14}

\newcommand{\lsAnnFourBev}{+18}

\newcommand{\lsAnnFourTotal}{+22}

\newcommand{\lsAnnTwoWp}{+11}

\newcommand{\lsAnnTwoHeat}{$-$3}

\newcommand{\lsAnnTwoBev}{+26}

\newcommand{\lsAnnTwoTotal}{+28}

\newcommand{\lsAnnAbsWp}{0.054}
\newcommand{\lsAnnAbsHeat}{0.193}
\newcommand{\lsAnnAbsBev}{0.105}
\newcommand{\lsAnnAbsTotal}{0.501}

\newcommand{\blTFourClean}{4}

\newcommand{\blTFourISwo}{0.54}

\newcommand{\bltubeClean}{7}

\newcommand{\bltubeISwo}{0.51}

\newcommand{\blSharedSpots}{13}
\newcommand{\blSharedPct}{39}
\newcommand{\blSharedRoutes}{13}

\newcommand{\blTFourVeh}{1.59}
\newcommand{\blTFourVehWo}{1.45}
\newcommand{\blTFourStat}{0.19}
\newcommand{\blTFourStatWo}{0.16}

\newcommand{\mtFireDef}{37.9}
\newcommand{\mtFireMot}{41.9}
\newcommand{\mtEDef}{20.6}
\newcommand{\mtEMot}{21.2}
\newcommand{\mtCatchDef}{97.9}
\newcommand{\mtCatchMot}{98.2}
\newcommand{\mtRecovered}{15}

\newcommand{\swDepCatch}{97.9}

\newcommand{\swCatchRandom}{37.9}

\newcommand{\swDepFullPct}{37.9}

\newcommand{\dhBase}{1.4}
\newcommand{\dhGeoShare}{24}
\newcommand{\dhGeoDis}{90}
\newcommand{\dhGeoCrit}{95}
\newcommand{\dhMlpDis}{96}
\newcommand{\dhMlpCrit}{99}

\newcommand{\smGradFracOne}{17.6}
\newcommand{\smGradUnOne}{$5.7\times10^{10}$}
\newcommand{\smGradUnMax}{$8.8\times10^{13}$}

\newcommand{\smLossUnLast}{67.3}
\newcommand{\smEpUnLast}{12}
\newcommand{\smLossFracTwelve}{0.88}
\newcommand{\smGainFracInit}{0.22}
\newcommand{\smGainUnInit}{1.36}
\newcommand{\smGainScInit}{0.22}
\newcommand{\smGainUnTFour}{$3.0\times10^{4}$}
\newcommand{\smGainUnTThree}{$2.0\times10^{4}$}
\newcommand{\smLossFrac}{0.650}
\newcommand{\smWpFrac}{0.064}
\newcommand{\smHmFrac}{0.035}

\newcommand{\smLossSc}{0.639}
\newcommand{\smWpSc}{0.064}
\newcommand{\smHmSc}{0.034}

\newcommand{\tcMissAdStop}{1.6}

\usepackage{booktabs}
\usepackage{multirow}
\usepackage{amsmath,amssymb}
\usepackage{pifont}
\usepackage{xspace}
\usepackage{tikz}
\usetikzlibrary{arrows.meta,positioning,fit,calc,backgrounds,shapes.misc,patterns}
\newcommand{\cmark}{\ding{51}}
\newcommand{\xmark}{\ding{55}}
\newcommand{\ours}{SpikeFuser\xspace}

\definecolor{cvprblue}{rgb}{0.21,0.49,0.74}
\usepackage[pagebackref,breaklinks,colorlinks,allcolors=cvprblue]{hyperref}
\newcommand{\supp}[1]{Suppl.~\emph{#1}}

\def\confName{CVPR}
\def\confYear{2027}

\title{Spike and Stop Early: Neuromorphic-Friendly End-to-End Driving\\with Risk-Aware Adaptive Ticks}

\author{Aref Ghoreishee \qquad Lifeng Zhou \qquad John Walsh \qquad Nagarajan Kandasamy\\
Electrical and Computer Engineering Department\\
Drexel University, Philadelphia, PA 19104}

\begin{document}
\maketitle
\begin{abstract}
Camera--LiDAR fusion transformers are a core building block of end-to-end autonomous driving, but they run at every control cycle on power-limited onboard computers.
Spiking neural networks (SNNs) replace multiply-accumulates with sparse accumulations on neuromorphic hardware, and spiking transformers perform well in vision, yet they run the same number of \emph{ticks} (synchronous update cycles of the chip) on every frame, whether the road ahead is empty or a vehicle cuts in.
We present \ours, a spiking camera--LiDAR fusion transformer for end-to-end driving, evaluated in closed loop.
Its encoders, multi-scale fusion transformers and perception decoders are spike-driven, and its attention replaces softmax with base-2 weights of integer spike scores, without exponentials, divisions or layer normalization.
\ours also adapts its ticks per frame without retraining its backbone: an exit head reads the frozen network after two of four ticks, and a geometric rule tied to the planned path and the controller's brake decision continues only when needed.
On the CARLA Longest6 benchmark, \ours reaches a driving score of \DSbase\ at an estimated \Ebase\,mJ per frame, $\annOverBase\times$ less compute energy than a dense counterpart of the same architecture, at a driving score comparable to the released TransFuser checkpoint in the same pipeline (\DSoff) and to its reported scores (42.5 single model, $47.3\pm5.7$ ensemble).
Adaptive ticks save another \tubeSaving\% at a driving score of \DStube.
Code: \url{https://github.com/Aref7792/Spikefuser}.
\end{abstract}

\section{Introduction}
\label{sec:intro}

End-to-end driving policies map raw sensor data directly to future waypoints~\cite{prakash2021multimodal,chitta2023transfuser,jaeger2023hidden,hu2023planning}.
TransFuser~\cite{chitta2023transfuser}, a widely used representative, fuses a camera image and a LiDAR bird's-eye view with transformers at four scales of two convolutional encoders and predicts waypoints with a recurrent decoder.
Such models run at every control cycle of the vehicle, so their energy per frame directly affects the power budget of the onboard computer.
Spiking neural networks (SNNs) are a promising way to lower it: neurons communicate with sparse binary or small-integer events, so that the dominant multiply-accumulate operations (MACs) become additions (ACs) that are only executed when a spike occurs~\cite{roy2019towards,ghoreishee2026ternaryq}, and neuromorphic processors execute exactly this kind of computation~\cite{merolla2014million,davies2018loihi,ghoreishee2026fuzzy}.

Spiking driving systems already address camera-based perception and planning on nuScenes~\cite{zhu2024autonomous}, multimodal decisions in Highway Environment~\cite{ghoreishee2025multimodal}, and camera-based planning evaluated on nuScenes and NAVSIM~\cite{zhang2026sdpad}.
\ours studies how to make a camera--LiDAR waypoint policy spike-driven and how to allocate its temporal computation using the planned path and the controller's brake decision, with evaluation in closed-loop CARLA driving.

\paragraph{Spike-driven fusion and attention.}
We build on integer-valued spiking layers~\cite{luo2024integer} and ternary-query/key attention~\cite{wang2025bipolar} within TransFuser's multi-scale fusion design~\cite{chitta2023transfuser}.
Layer normalization becomes batch normalization, which folds into the weights and thresholds at inference~\cite{ioffe2015batch}; the learned weight layers receive spikes except for the input convolutions and the small waypoint GRU (\cref{sec:method}).
The principal model uses fractional-exponent base-2 weights, which, unlike binary spiking attention maps~\cite{zhou2023spikformer,yao2023spikedriven}, keep the relative weighting of tokens, but whose attention--value product retains multiplications.
For exact integer power-of-two weights, we adapt Shiftmax~\cite{wang2025bipolar} by shifting the integer scores and using a normalized surrogate gradient.
In our fusion architecture, this combined modification enables training under a recipe for which the unscaled variant diverges.
We evaluate the exact variant separately and keep its arithmetic and energy assumptions distinct.

\paragraph{Controller-aware temporal exits.}
An SNN processes each sensor frame in $T$ neural update steps, or \emph{ticks}, distinct from the 10\,Hz control cycle. Additional ticks increase the repeated computation; the estimated energy also depends on spike activity and fixed per-frame overhead.
Prior SNN early-exit methods adapt the number of inference steps using classification confidence or learned timestep-selection policies~\cite{li2023seenn,li2023unleashing}.
Our policy predicts continuous waypoints, and its continuation rule is expressed in quantities used by the driving system: detected objects near the planned path and the predicted speed's distance from the controller's brake threshold.
We train an exit head on the frozen four-tick backbone so that the original full-computation path remains available.
Our objective is to reduce the inference cost of an existing checkpoint; a separately trained two-tick network remains an alternative, which we also evaluate.

\paragraph{Contributions.}
\begin{itemize}
\item \ours, a multi-scale camera--LiDAR spiking fusion policy for closed-loop waypoint control on Longest6. We evaluate its driving behavior and estimated energy against explicitly identified non-spiking references.
\item Exact bit-shift attention, in which every attention weight is a power of two, so attention needs only shifts and additions. Shifting the integer scores and normalizing the gradient make it trainable from scratch, and it drives comparably to fractional base-2 attention.
\item A controller-aware temporal-exit mechanism for a frozen four-tick backbone. A separately trained exit head and geometric continuation rule reduce estimated compute energy by \tubeSaving\%, with mean driving score changing from \DSbase\ to \DStube\ across three traffic seeds.
\end{itemize}
We support these contributions with paired route statistics, memory-model sensitivity, and analyses of continuation decisions and failure cases.

\section{Related Work}
\label{sec:related}

\paragraph{End-to-end driving.}
We build on TransFuser's multi-scale camera--LiDAR fusion and waypoint-to-PID control formulation~\cite{prakash2021multimodal,chitta2023transfuser}.
Our evaluation examines the effects of spiking computation and temporal exits on this driving interface, with backbone differences and energy-reference architectures identified explicitly.
We use the released TransFuser checkpoint as a driving reference in the same pipeline.

\paragraph{Spiking driving systems.}
SAD~\cite{zhu2024autonomous} integrates camera-based perception, prediction, and planning on nuScenes.
Ghoreishee et al.~\cite{ghoreishee2025multimodal} use ternary spiking fusion of rendered BEV, LiDAR, and heading observations for discrete high-level actions in Highway Environment.
SDPAD~\cite{zhang2026sdpad} develops a camera-based spike-driven planner evaluated on nuScenes and NAVSIM.
Our system combines front-camera and LiDAR observations for continuous waypoint prediction and PID control on CARLA Longest6, and studies how a frozen policy can selectively continue spiking.

\paragraph{Spiking transformers.}
Spikformer and subsequent spike-driven architectures develop spiking attention and residual designs~\cite{zhou2023spikformer,yao2023spikedriven,yao2024spikedrivenv2,zhou2023spikingformer}.
Integer-valued spiking layers support dense visual prediction~\cite{luo2024integer}, and bipolar self-attention introduces ternary queries and keys with Shiftmax normalization~\cite{wang2025bipolar}.
We combine these components in multi-scale sensor fusion and study score shifting with a normalized surrogate gradient for exact attention in this architecture.
The fractional and exact attention variants are reported separately.

\paragraph{Adaptive computation and early exit.}
Early-exit networks and adaptive computation allocate inference according to an input-dependent decision~\cite{teerapittayanon2016branchynet,huang2018msdnet,graves2016adaptive}.
Temporal SNN exits include confidence-based and learned selection mechanisms~\cite{li2023seenn,li2023unleashing}.
We formulate continuation for waypoint control using the planned path, detected vehicles, and the controller's brake threshold, with an exit head trained on a frozen backbone.
The rule is evaluated empirically through closed-loop driving and decision analysis; it does not provide a formal safety guarantee.

\paragraph{Energy estimation.}
We use operation-count estimates with stated arithmetic costs and memory assumptions~\cite{horowitz2014energy,lemaire2022analytical,dampfhoffer2023snns}.
The analysis distinguishes the evaluated attention variants and identifies the architecture associated with each energy reference.

\section{Method}
\label{sec:method}

\begin{figure*}[t]
\centering
\resizebox{\textwidth}{!}{%
\begin{tikzpicture}[
  font=\sffamily\small, >={Stealth[length=2.2mm]},
  box/.style={rounded corners=2pt, minimum height=9mm, inner sep=2pt, align=center, line width=0.6pt},
  inp/.style={box, draw=black!45, fill=white, minimum width=15mm},
  real/.style={box, draw=black!55, fill=black!6, minimum width=11mm},
  enc/.style={box, draw=cvprblue, fill=cvprblue!12, minimum width=14mm},
  tf/.style={box, draw=green!50!black, fill=green!13, minimum width=14mm, minimum height=10mm},
  ada/.style={box, draw=orange!85!black, fill=orange!13},
  tstep/.style={draw=black!55, minimum width=6.5mm, minimum height=6mm, inner sep=0pt, font=\sffamily\footnotesize},
  arr/.style={->, black!70, line width=0.6pt},
  barr/.style={<->, cvprblue!80!black, line width=0.6pt},
  lab/.style={font=\sffamily\scriptsize, black!60, inner sep=1pt},
  panel/.style={draw=black!25, rounded corners=4pt, line width=0.5pt}]

\node[inner sep=0pt, draw=black!30] (cam) at (0, 1.65) {\includegraphics[width=31mm]{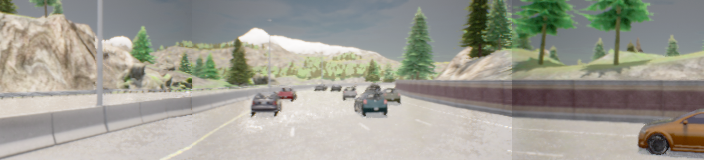}};
\node[lab, anchor=south] at (cam.north) {camera};
\node[inner sep=0pt, draw=black!30] (lid) at (0,-1.65) {\includegraphics[width=15mm]{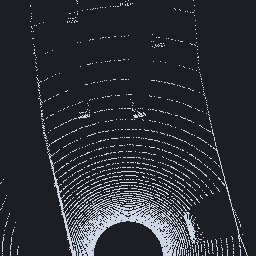}};
\node[lab, anchor=south] at (lid.north) {LiDAR BEV};
\node[real] (cin) at (2.55, 1.65) {input\\[-1pt]conv};
\node[real] (lin) at (2.55,-1.65) {input\\[-1pt]conv};
\draw[arr] (cam) -- (cin); \draw[arr] (lid) -- (lin);
\foreach \i/\x in {1/4.45, 2/6.45, 3/8.45, 4/10.45} {
  \node[enc] (c\i) at (\x, 1.65) {stage \i\\[-1pt]{\scriptsize I-LIF}};
  \node[enc] (l\i) at (\x,-1.65) {stage \i\\[-1pt]{\scriptsize I-LIF}};
  \node[tf]  (t\i) at (\x, 0)    {fusion\\[-1pt]transformer};
  \draw[barr] (c\i) -- (t\i); \draw[barr] (l\i) -- (t\i);
}
\draw[arr] (cin) -- (c1); \draw[arr] (lin) -- (l1);
\foreach \i/\j in {1/2, 2/3, 3/4} { \draw[arr] (c\i) -- (c\j); \draw[arr] (l\i) -- (l\j); }
\node[enc, minimum width=12mm] (pool) at (12.45, 0) {pool\\[-1pt]+\,sum};
\draw[arr] (c4.east) -| (pool.north); \draw[arr] (l4.east) -| (pool.south);
\node (zt) at (13.6, 0) {$\mathbf{z}_t$};
\draw[arr] (pool) -- (zt);
\node[lab, align=center] at (5.45, 0.82) {tokens};
\begin{scope}[on background layer]
  \node[panel, fit=(cam)(lid)(pool)(zt), inner xsep=10pt, inner ysep=12pt] (pa) {};
  \draw[black!15, rounded corners=4pt, line width=0.5pt] ($(pa.north west)+(0.12,-0.12)$) rectangle ($(pa.south east)+(0.12,-0.12)$);
  \draw[black!10, rounded corners=4pt, line width=0.5pt] ($(pa.north west)+(0.24,-0.24)$) rectangle ($(pa.south east)+(0.24,-0.24)$);
\end{scope}
\node[anchor=south west, font=\sffamily\small\bfseries, inner sep=2pt] at (pa.north west) {(a) Spiking TransFuser, run for ticks $t = 1, \dots, T$};

\begin{scope}[xshift=15.2cm]
\node[tstep, fill=cvprblue!25] (s1) at (0.3, 2.1) {1};
\node[tstep, fill=cvprblue!25, right=0pt of s1] (s2) {2};
\node[tstep, pattern=north east lines, pattern color=black!30, right=0pt of s2] (s3) {3};
\node[tstep, pattern=north east lines, pattern color=black!30, right=0pt of s3] (s4) {4};
\node[lab, anchor=west, align=left] at ($(s4.east)+(0.12,0)$) {ticks $1..K$ always, $K{+}1..T$ only if needed};
\node[ada, minimum width=27mm] (exit) at (1.45, 0.75) {exit head $g_K$ on $\bar{\mathbf{z}}_K$};
\node[enc, minimum width=27mm] (det) at (1.45,-0.75) {detection head\\[-1pt]after $K$ ticks};
\node[ada, minimum width=22mm, minimum height=13mm] (rule) at (5.05, 0) {path tube\\[-1pt]+ decision\\[-1pt]margin};
\draw[arr] (exit.east) -- node[lab, above] {$\hat{\mathbf{w}}_K$} ++(0.6,0) |- ($(rule.west)+(0,0.25)$);
\draw[arr] (det.east) -- node[lab, below] {boxes $\mathbf{c}_j$} ++(0.6,0) |- ($(rule.west)+(0,-0.25)$);
\node[ada, minimum width=30mm] (stop) at (9.0, 0.75) {stop after $K$ ticks:\\[-1pt]drive with $\hat{\mathbf{w}}_K$};
\node[real, minimum width=30mm] (cont) at (9.0,-0.75) {run ticks $K{+}1..T$:\\[-1pt]drive with $\mathbf{w}_T$};
\draw[arr, orange!85!black] (rule.east) -- ++(0.45,0) coordinate (rf) |- (stop.west);
\draw[arr] (rf) |- (cont.west);
\node[lab, anchor=south east, align=right] at ($(rf |- stop.west)+(-0.05,0.04)$) {neither cue\\[-1pt]triggered};
\node[lab, anchor=north] at ($(rf |- cont.west)+(0.42,0)$) {else};
\node[real, minimum width=11mm] (pid) at (11.65, 0) {PID};
\draw[arr] (stop.east) -| (pid.north); \draw[arr] (cont.east) -| (pid.south);
\node[inner sep=0pt, draw=black!30, anchor=north west] (tubeimg) at (0.1,-1.75) {\includegraphics[height=27mm]{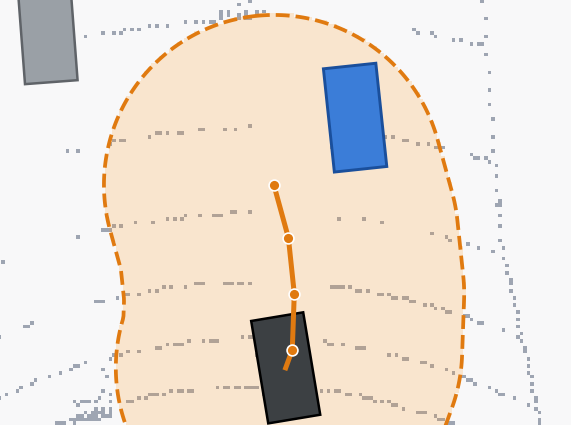}};
\node[font=\sffamily\small\bfseries, anchor=north west] (clab) at ($(tubeimg.north east)+(0.25,0.05)$) {(c) Path tube (CARLA frame)};
\node[lab, anchor=north west, align=left, font=\sffamily\footnotesize, text=black!75] at ($(clab.south west)+(0,-0.12)$) {%
  \tikz\fill[black!75](0,0) rectangle (0.28,0.16);~ego vehicle\quad
  \tikz{\draw[orange!85!black, line width=0.8pt](0,0.08)--(0.3,0.08); \fill[orange!85!black](0.3,0.08) circle (1.6pt);}~planned waypoints $\hat{\mathbf{w}}_K$\\[3pt]
  \tikz{\fill[orange!20](0,0) rectangle (0.3,0.16); \draw[orange!85!black, densely dashed](0,0) rectangle (0.3,0.16);}~distance $c_0 + t_r v$ to the planned waypoints\\[3pt]
  \tikz\fill[cvprblue](0,0) rectangle (0.28,0.16);~detected box centre within that distance $\Rightarrow$ run all $T$ ticks\\[3pt]
  \tikz\fill[black!35](0,0) rectangle (0.28,0.16);~vehicle away from the plan $\Rightarrow$ ignored};
\coordinate (cbot) at (tubeimg.south west); \coordinate (cright) at (12.1,-1.75);
\end{scope}
\draw[arr] (zt.east) -- ++(0.35,0) coordinate (zf) |- (exit.west);
\draw[arr] (zf) |- (det.west);
\begin{scope}[on background layer]
  \node[panel, fit=(s1)(exit)(det)(pid)(stop)(cont)(clab)(cbot)(cright)(tubeimg), inner xsep=8pt, inner ysep=8pt] (pb) {};
\end{scope}
\node[anchor=south west, font=\sffamily\small\bfseries, inner sep=2pt] at (pb.north west) {(b) Adaptive ticks};

\node[anchor=north west, font=\sffamily\footnotesize, align=left] at ($(pa.south west)+(0.05,-0.5)$) {%
  \tikz\node[enc, minimum width=5mm, minimum height=3.5mm]{};~spiking (I-LIF) \quad
  \tikz\node[tf, minimum width=5mm, minimum height=3.5mm]{};~spiking fusion transformer, base-2 attention (\cref{fig:block}) \\[2pt]
  \tikz\node[real, minimum width=5mm, minimum height=3.5mm]{};~real-valued \quad
  \tikz\node[ada, minimum width=5mm, minimum height=3.5mm]{};~adaptive ticks};
\end{tikzpicture}}
\caption{\textbf{Overview of \ours.} (a) Camera and LiDAR are encoded by RegNet stages with integer spiking neurons (I-LIF), which exchange information through four spiking fusion transformers with base-2 attention after every stage. The network runs for $T{=}4$ ticks and produces fused features $\mathbf{z}_t$ at every tick; learned weight layers receive spikes except for the input convolutions and waypoint GRUs. (b) After $K{=}2$ ticks, an exit head on the frozen network predicts waypoints $\hat{\mathbf{w}}_K$, and the path-tube rule decides from the plan and the detected vehicles whether to drive with them or to run the remaining ticks and use the $T$-tick waypoints $\mathbf{w}_T$. (c) A frame of the training data: the rule continues because a detected box centre lies within the speed-dependent distance of one of the four discrete planned waypoints, whereas the vehicle away from the plan is ignored; the test uses box centres and waypoints, not a continuous footprint clearance. The rule also continues if the planned speed is close to the controller's brake threshold.}
\label{fig:arch}
\end{figure*}
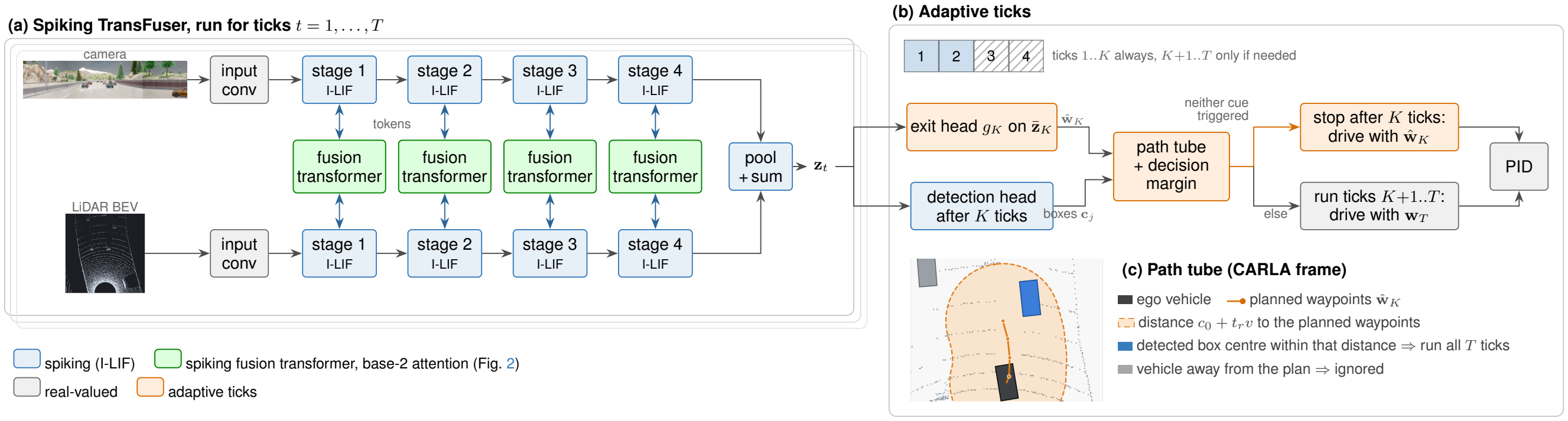

We build on TransFuser~\cite{chitta2023transfuser} (\cref{sec:transfuser}), convert it into a spiking network with integer, ternary and binary neurons and foldable normalization (\cref{sec:snn}), replace softmax attention by base-2 attention (\cref{sec:bitshift}), and add adaptive ticks that shorten the trained computation per frame without retraining its backbone (\cref{sec:adaptive}); \cref{fig:arch} gives an overview.

\subsection{Preliminaries}
\label{sec:transfuser}
\paragraph{TransFuser.}
TransFuser encodes a front camera image ($160{\times}704$ pixels) and a LiDAR bird's-eye-view histogram ($256{\times}256$ cells of $0.125$\,m, two height bins, plus a rasterized target point) with two RegNet~\cite{radosavovic2020designing} backbones.
After each of the four stages, both feature maps are average-pooled to 174 tokens ($5{\times}22$ image, $8{\times}8$ LiDAR), fused by a transformer with four blocks and four heads, upsampled and added back.
A GRU decodes the pooled features into four waypoints $\mathbf{w}$, conditioned on the target point; auxiliary heads (CenterNet~\cite{zhou2019objects} vehicle detection, BEV semantics, depth and semantic segmentation) provide additional supervision.
A PID controller brakes when the planned speed $v^*(\mathbf{w}) = 2\|\mathbf{w}_0 - \mathbf{w}_1\|$ falls below $b(v) = \max(b_0, v/\rho)$ for the current speed $v$, with $b_0{=}0.4$\,m/s and $\rho{=}1.1$.

\paragraph{Spiking neurons.}
A spiking layer integrates its input $x_t$ over $T$ ticks in a membrane potential and emits spikes $s_t$ at a threshold $\vartheta$; for a leaky integrate-and-fire (LIF) neuron, $h_t = \beta h_{t-1} + x_t - \vartheta s_{t-1}$ and $s_t = \mathbf{1}[h_t > \vartheta]$.
Because $s_t$ is binary, the next layer only accumulates the weights of active inputs (ACs instead of MACs), the source of SNN efficiency on neuromorphic hardware~\cite{roy2019towards,davies2018loihi}; training uses surrogate gradients for the threshold~\cite{neftci2019surrogate}.

\subsection{A spiking TransFuser}
\label{sec:snn}
\ours runs the whole network for $T{=}4$ ticks with direct input encoding (the same images at every tick), the usual budget of spiking transformers~\cite{zhou2023spikformer,yao2023spikedriven}; with two, the network plans as accurately on training frames but has higher detection and BEV losses (\cref{sec:exp_ablations}), and four ticks leave room for an early exit after two that reduces energy without retraining the backbone (\cref{sec:adaptive}).
Every weight layer between the input convolutions and the waypoint decoder receives spikes; residual additions, folded batch normalizations, attention row maxima and the tick average are element-wise.

\paragraph{Integer neurons for convolutional encoders and decoders.}
A binary neuron represents only $T{+}1$ activation levels over $T$ ticks; as observed for spiking object detection~\cite{luo2024integer}, this limited resolution motivates integer LIF (I-LIF) neurons, which we use in both encoders, the top-down path and all perception decoders:
\begin{equation}
\begin{aligned}
u_t &= h_{t-1} + x_t, \qquad s_t = \mathrm{clip}\big(\mathrm{round}(u_t/\vartheta),\, 0,\, D\big),\\
h_t &= \beta\,(u_t - \vartheta s_t),
\end{aligned}
\label{eq:ilif}
\end{equation}
trained with a straight-through gradient.
An integer spike $s_t \in \{0, \dots, D\}$ equals $s_t$ binary spikes in $D$ virtual sub-steps, so the receiving layer still only accumulates weights, at a resolution of $TD{+}1$ levels.
We use $D{=}4$, $\beta{=}0.25$ and $\vartheta{=}1$~\cite{luo2024integer}: a layer's cost grows linearly with the spike values, and the combined configuration with $D{=}4$ matches the non-spiking reference's waypoint loss after 10 epochs on 384 frames, while its total loss remains higher (\supp{Neuron configuration}); the leak $\beta{=}2^{-2}$ is a bit shift, and since the reset by subtraction precedes the leak, the membrane carries the decayed residual after spike emission.

\paragraph{Spiking fusion transformers.}
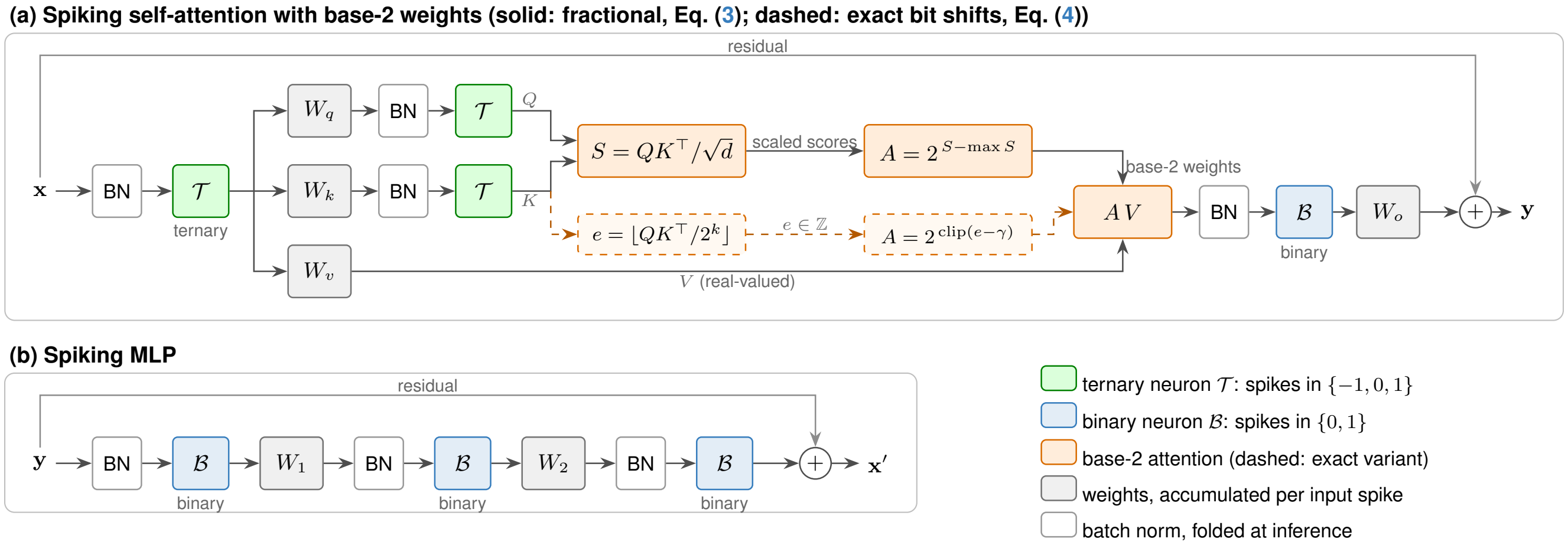
\begin{figure*}[t]
\centering
\resizebox{\textwidth}{!}{%
\begin{tikzpicture}[
  font=\sffamily\small, >={Stealth[length=2.2mm]},
  box/.style={rounded corners=2pt, minimum height=7.5mm, inner sep=2pt, align=center, line width=0.6pt},
  lin/.style={box, draw=black!55, fill=black!6, minimum width=9mm},
  bn/.style={box, draw=black!40, fill=white, minimum width=7mm, font=\sffamily\footnotesize},
  ter/.style={box, draw=green!50!black, fill=green!14, minimum width=8mm},
  bin/.style={box, draw=cvprblue, fill=cvprblue!14, minimum width=8mm},
  sft/.style={box, draw=orange!85!black, fill=orange!14, minimum width=24mm},
  exa/.style={sft, dashed, fill=orange!5, minimum height=5.8mm, font=\sffamily\footnotesize},
  darr/.style={->, orange!70!black, line width=0.6pt, dashed},
  sum/.style={draw=black!70, circle, inner sep=0pt, minimum size=4.5mm, line width=0.6pt},
  arr/.style={->, black!70, line width=0.6pt},
  res/.style={->, black!45, line width=0.6pt},
  lab/.style={font=\sffamily\scriptsize, black!60, inner sep=1pt},
  panel/.style={draw=black!25, rounded corners=4pt, line width=0.5pt}]

\node (x) at (0,0) {$\mathbf{x}$};
\node[bn]  (bn1) at (1.1,0) {BN};
\node[ter] (s)   at (2.3,0) {$\mathcal{T}$};
\node[lin] (wq) at (4.0, 1.15) {$W_q$};
\node[lin] (wk) at (4.0, 0)    {$W_k$};
\node[lin] (wv) at (4.0,-1.15) {$W_v$};
\node[bn]  (bq) at (5.2, 1.15) {BN};
\node[bn]  (bk) at (5.2, 0)    {BN};
\node[ter] (tq) at (6.35, 1.15) {$\mathcal{T}$};
\node[ter] (tk) at (6.35, 0)    {$\mathcal{T}$};
\node[sft] (S)  at (8.9, 0.575) {$S = QK^{\top}/\sqrt{d}$};
\node[sft] (A)  at (13.0, 0.575) {$A = 2^{\,S - \max S}$};
\node[exa] (S2) at (8.9,-0.62) {$e = \lfloor QK^{\top}/2^{k} \rfloor$};
\node[exa] (A2) at (13.0,-0.62) {$A = 2^{\,\mathrm{clip}(e - \gamma)}$};
\node[sft, minimum width=14mm] (AV) at (15.5, -0.3) {$A\,V$};
\node[bn]  (ba) at (16.95,-0.3) {BN};
\node[bin] (bo) at (18.1,-0.3) {$\mathcal{B}$};
\node[lin] (wo) at (19.3,-0.3) {$W_o$};
\node[sum] (p1) at (20.55,-0.3) {$+$};

\draw[arr] (x) -- (bn1); \draw[arr] (bn1) -- (s);
\draw[arr] (s.east) -- ++(0.35,0) coordinate (fork) -- (wk);
\draw[arr] (fork) |- (wq); \draw[arr] (fork) |- (wv);
\draw[arr] (wq) -- (bq); \draw[arr] (bq) -- (tq);
\draw[arr] (wk) -- (bk); \draw[arr] (bk) -- (tk);
\draw[arr] (tq.east) -- node[lab, above, pos=0.45] {$Q$} ++(0.55,0) |- ($(S.west)+(0,0.15)$);
\draw[arr] (tk.east) -- node[lab, below, pos=0.45] {$K$} ++(0.55,0) |- ($(S.west)+(0,-0.15)$);
\draw[arr] (S) -- node[lab, above] {scaled scores} (A);
\draw[darr] ($(tk.east)+(0.55,0)$) |- (S2.west);
\draw[darr] (S2) -- node[lab, above] {$e \in \mathbb{Z}$} (A2);
\draw[darr] (A2.east) -- ++(0.3,0) coordinate (ael) |- (AV.west);
\draw[arr] (A.east) -| node[lab, pos=0.75, right] {base-2 weights} (AV.north);
\draw[arr] (wv.east) -- node[lab, below, pos=0.5] {$V$ (real-valued)} (wv.east -| AV.south) -- (AV.south);
\draw[arr] (AV) -- (ba); \draw[arr] (ba) -- (bo); \draw[arr] (bo) -- (wo); \draw[arr] (wo) -- (p1);
\node (yout) at ($(p1)+(0.75,0)$) {$\mathbf{y}$}; \draw[arr] (p1) -- (yout);
\draw[res] (x.north) -- ++(0,1.75) coordinate (rtop) -| node[lab, pos=0.25, above] {residual} (p1.north);
\node[lab, below=0.5mm of s] {ternary};
\node[lab, below=0.5mm of bo] {binary};

\begin{scope}[on background layer]
  \node[panel, fit=(x)(wq)(wv)(S)(A)(AV)(p1)(yout)(rtop), inner xsep=8pt, inner ysep=9pt] (pa) {};
\end{scope}
\node[anchor=south west, font=\sffamily\small\bfseries, inner sep=2pt] at (pa.north west) {(a) Spiking self-attention with base-2 weights (solid: fractional, \cref{eq:bitshift}; dashed: exact bit shifts, \cref{eq:shiftmax_scaled})};

\begin{scope}[yshift=-3.9cm]
\node (x2) at (0,0) {$\mathbf{y}$};
\node[bn]  (n1) at (1.1,0) {BN};
\node[bin] (b1) at (2.3,0) {$\mathcal{B}$};
\node[lin] (w1) at (3.6,0) {$W_1$};
\node[bn]  (n2) at (4.85,0) {BN};
\node[bin] (b2) at (6.05,0) {$\mathcal{B}$};
\node[lin] (w2) at (7.35,0) {$W_2$};
\node[bn]  (n3) at (8.6,0) {BN};
\node[bin] (b3) at (9.8,0) {$\mathcal{B}$};
\node[sum] (p2) at (11.1,0) {$+$};
\node (x3) at (12.0,0) {$\mathbf{x}'$};
\foreach \a/\b in {x2/n1, n1/b1, b1/w1, w1/n2, n2/b2, b2/w2, w2/n3, n3/b3, b3/p2, p2/x3} \draw[arr] (\a) -- (\b);
\draw[res] (x2.north) -- ++(0,0.75) coordinate (rtop2) -| node[lab, pos=0.25, above] {residual} (p2.north);
\node[lab, below=0.5mm of b1] {binary}; \node[lab, below=0.5mm of b2] {binary}; \node[lab, below=0.5mm of b3] {binary};
\begin{scope}[on background layer]
  \node[panel, fit=(x2)(x3)(p2)(rtop2)(b1.south), inner xsep=8pt, inner ysep=9pt] (pb) {};
\end{scope}
\node[anchor=south west, font=\sffamily\small\bfseries, inner sep=2pt] at (pb.north west) {(b) Spiking MLP};
\end{scope}

\node[anchor=west, font=\sffamily\footnotesize, align=left] at (14.2,-3.75) {%
  \tikz\node[ter, minimum width=5mm, minimum height=3.5mm]{};~ternary neuron $\mathcal{T}$: spikes in $\{-1, 0, 1\}$\\[1.5pt]
  \tikz\node[bin, minimum width=5mm, minimum height=3.5mm]{};~binary neuron $\mathcal{B}$: spikes in $\{0, 1\}$\\[1.5pt]
  \tikz\node[sft, minimum width=5mm, minimum height=3.5mm]{};~base-2 attention (dashed: exact variant)\\[1.5pt]
  \tikz\node[lin, minimum width=5mm, minimum height=3.5mm]{};~weights, accumulated per input spike\\[1.5pt]
  \tikz\node[bn, minimum width=5mm, minimum height=3.5mm]{};~batch norm, folded at inference};
\end{tikzpicture}}
\caption{\textbf{Spiking fusion transformer block} of \ours (\cref{eq:block}), applied to the 174 camera and LiDAR tokens $\mathbf{x}$ at every tick; (a) produces $\mathbf{y}$, (b) the block output $\mathbf{x}'$. Every linear layer receives spikes and only accumulates its weights. (a) Queries and keys are ternary, so $QK^\top$ is an integer sum. Solid: the weights $2^{S-\max S}$ (\cref{eq:bitshift}) have fractional exponents, come from a look-up table and are multiplied with the values. Dashed: the exact variant (\cref{eq:shiftmax_scaled}) shifts the integer scores by $k$ bits and normalizes by a power of two, so every weight is an exact power of two and $AV$ becomes shift-and-add. (b) The MLP uses binary neurons. Batch normalizations fold into the weights and thresholds at inference.}
\label{fig:block}
\end{figure*}

Each of the four fusion transformers processes the 174 camera and LiDAR tokens $\mathbf{x}$ of its stage at every tick with four blocks (\cref{fig:block}).
Denoting ternary and binary LIF neurons by $\mathcal{T}(\cdot)$ and $\mathcal{B}(\cdot)$, a block maps the tokens $\mathbf{x}$ of tick $t$ to $\mathbf{x}'$ by
\begin{equation}
\begin{aligned}
\mathbf{s} &= \mathcal{T}\big(\mathrm{BN}(\mathbf{x})\big), \qquad V = W_v \mathbf{s},\\
Q &= \mathcal{T}\big(\mathrm{BN}(W_q \mathbf{s})\big), \quad K = \mathcal{T}\big(\mathrm{BN}(W_k \mathbf{s})\big),\\
\mathbf{y} &= \mathbf{x} + W_o\, \mathcal{B}\Big(\mathrm{BN}\big(\mathrm{Attn}(Q, K, V)\big)\Big),\\
\mathbf{x}' &= \mathbf{y} + \mathcal{B}\Big(\mathrm{BN}\big(W_2\, \mathcal{B}\big(\mathrm{BN}(W_1\, \mathcal{B}(\mathrm{BN}(\mathbf{y})))\big)\big)\Big),
\end{aligned}
\label{eq:block}
\end{equation}
with the base-2 attention $\mathrm{Attn}$ of \cref{sec:bitshift}, computed per head; biases are omitted, and every neuron carries its membrane potential from tick $t{-}1$ to $t$.
Every linear layer thus receives spikes and only accumulates its weights.
The block input, queries and keys use \emph{ternary} neurons, $s_t \in \{-1, 0, +1\}$, which emit a negative spike below $-\vartheta$: binary queries and keys only count coinciding positive spikes and cannot distinguish an anti-aligned key from an unrelated one, whereas ternary spikes count agreeing minus disagreeing components and approximate the real-valued dot product more closely~\cite{wang2025bipolar}.
Since products of ternary values are ternary, $QK^\top$ needs only additions and subtractions and yields integer scores.
The attention output and the MLP use binary neurons, because their spikes only drive linear layers, where a binary spike costs a single accumulation; we keep this low-precision design inside the transformers, which act on few tokens, and a configuration combining a $D{=}8$ camera encoder with integer neurons in the transformers diverged in our experiments.

\paragraph{Normalization and readout.}
Layer normalization needs token statistics at run time and cannot be folded into the weights; we replace it by batch normalization over the channels of all tokens~\cite{ioffe2015batch}, an affine map at inference that folds into the preceding weights and neuron thresholds, so \ours contains no layer normalization.
The pooled camera and LiDAR features are averaged over the ticks and decoded by the real-valued GRU, which runs once per frame (0.001\,mJ in our estimate).

\subsection{Base-2 attention}
\label{sec:bitshift}
With ternary queries $Q$ and keys $K$ of head dimension $d$, $QK^\top$ consists of integers in $[-d, d]$, so the scaled scores $S = QK^\top/\sqrt{d}$ lie on a grid of step $1/\sqrt{d}$.
Softmax would map them through $\exp(\cdot)$ and divide by the row sum, neither of which is available on an accumulate-only substrate.
We instead use base-2 weights relative to the row maximum,
\begin{equation}
A_{ij} = 2^{\,\mathrm{clip}(S_{ij} - \max_{j'} S_{ij'},\, -30,\, 30)}, \quad \mathrm{Attn} = A\,V ,
\label{eq:bitshift}
\end{equation}
without normalization; the unnormalized weighted sum is followed by batch normalization and a spiking neuron.
Since the score differences are integer multiples of $1/\sqrt{d}$, every weight comes from a look-up table indexed by an integer, so the attention needs neither exponentials nor divisions; the product $AV$, however, still multiplies the values by these weights.
It differs from Shiftmax~\cite{wang2025bipolar}, a bit-shift approximation of softmax with ternary queries and keys, by omitting its power-of-two row normalization and, like softmax attention, scaling the scores by $1/\sqrt{d}$, which makes the exponents fractional: in this first formulation, the attention multiplications still account for 3.9\,mJ (14\%) of the estimated compute energy.

\paragraph{Exact bit shifts.}
To remove them, every weight must be an exact power of two. Rounding the exponents of \cref{eq:bitshift} after training yields weights the network was never trained with, and Shiftmax on unscaled integer scores diverges in training (\supp{Exact base-2 attention}); we therefore train with exact powers of two, shifting the integer scores right by $k$ bits ($2^k \approx \sqrt{d}$) before the Shiftmax normalization:
\begin{equation}
\begin{aligned}
M_{ij} &= (QK^\top)_{ij}, \qquad
e_{ij} = \left\lfloor M_{ij}/2^k \right\rfloor,\\
\gamma_i &= \left\lceil \log_2 \sum_{j'} 2^{e_{ij'}} \right\rceil,\\
A_{ij} &= 2^{\,\mathrm{clip}(e_{ij}-\gamma_i,\,-30,\,0)}.
\end{aligned}
\label{eq:shiftmax_scaled}
\end{equation}
The implementation clips the integer exponent to $[-30,0]$ and uses a normalized surrogate gradient with a straight-through floor during training; this produces exact power-of-two weights, and in our training run the loss follows that of the fractional formulation (\supp{Exact base-2 attention}).
Our software evaluation uses floating-point operations to simulate the power-of-two weights; the shift-and-add cost describes an arithmetic mapping, not a measured integer-shift kernel.

\subsection{Adaptive ticks}
\label{sec:adaptive}
We lower the inference cost of an already trained four-tick policy while keeping its backbone fixed: a separately trained exit head reads the network after $K$ ticks, and a rule decides per frame whether to continue the original computation.
Since a spiking network computes causally in time, its state after $K < T$ ticks is a prefix of the full computation: stopping saves the remaining ticks, and continuing reuses the first $K$, so the energy per frame is
\begin{equation}
E = E_\mathrm{drive}(K) + E_\mathrm{rule}(K) + p\,\big(E_\mathrm{drive}(T) - E_\mathrm{drive}(K)\big),
\label{eq:adaptive_energy}
\end{equation}
where $p$ is the fraction of frames that continue.
We use $K{=}2$: $K{=}3$ bounds the saving at about 20\%, while after a single tick the network's own detections, on which our rule relies, are markedly worse than after two (\cref{tab:tk}).

\paragraph{Exit head on the frozen network.}
The trained waypoint GRU is not usable on features averaged over two ticks (its brake decision agrees with the $T$-tick decision on only 51\% of the frames).
Training the backbone for early exits changes the $T$-tick path as well and degraded closed-loop driving on six screening routes (\cref{tab:exit}); since the hard frames go to that path, we keep the network \emph{frozen} and train only a separate exit head $g_K$, a copy of the waypoint decoder initialized from its weights, on the time average $\bar{\mathbf{z}}_K$ of the first $K$ ticks of the fused features.
With $\hat{\mathbf{w}}_K = g_K(\bar{\mathbf{z}}_K)$ and the network's own $T$-tick waypoints $\mathbf{w}_T$,
\begin{equation}
\begin{aligned}
\mathcal{L}_\mathrm{exit} = {} & \|\hat{\mathbf{w}}_K - \mathbf{w}^\mathrm{gt}\|_1 + \|\hat{\mathbf{w}}_K - \mathbf{w}_T\|_1 \\
& + \big|v^*(\hat{\mathbf{w}}_K) - v^*(\mathbf{w}_T)\big| ,
\end{aligned}
\label{eq:exitloss}
\end{equation}
combining imitation, self-distillation~\cite{hinton2015distilling} and agreement of the planned speed that drives the brake decision.

\paragraph{Path-tube stopping rule.}
The rule must be cheap and must not need the $T$-tick output; temporal-exit criteria developed for classification~\cite{li2023seenn,li2023unleashing} do not directly apply to waypoint regression.
We use two observable cues for allocating additional computation: detected vehicles close to the planned path, and a planned speed close to the controller's switch between driving and braking.
Let $\mathbf{c}_j$ be the centres of the vehicles detected by the CenterNet head after $K$ ticks, in the same ego-vehicle frame as the waypoints.
The policy continues to $T$ ticks if
\begin{align}
&\min_{i,j}\, \|\hat{\mathbf{w}}_{K,i} - \mathbf{c}_j\| < c_0 + t_r\, v \quad\text{or} \label{eq:tube}\\
&\big|v^*(\hat{\mathbf{w}}_K) - b(v)\big| \,/\, \sigma\big(v^*(\hat{\mathbf{w}}_K)\big) < \kappa , \label{eq:margin}
\end{align}
and drives with $\hat{\mathbf{w}}_K$ otherwise.
The \emph{path tube} (\cref{eq:tube}) compares the distance between four discrete waypoints and the current detected box centres with a speed-dependent radius, with a minimum gap $c_0$ and the distance covered in a reaction time $t_r$, inspired by the geometric envelopes of rule-based safety models~\cite{shalevshwartz2017formal}; it is a continuation heuristic without a formal safety guarantee.
Unlike a proximity rule, it ignores close objects away from the plan, such as parked cars or oncoming traffic, and reacts to vehicles beside the planned path, since the distance is measured to every waypoint; it does not anticipate the motion of other vehicles.
The \emph{decision margin} (\cref{eq:margin}) measures the distance of the planned speed to the controller's brake threshold in units of $\sigma(v^*)$, a robust spread of the exit head's planned-speed difference to the $T$-tick network per speed bin.
The rule uses waypoint and detection outputs from the first $K$ ticks; evaluating the detection head incurs the additional cost $E_\mathrm{rule}(K)$ in \cref{eq:adaptive_energy} (1.2\,mJ).
The distance threshold $c_0$ is in metres, $t_r$ in seconds, and $\kappa$ is dimensionless; $\sigma(v^*)$ is a speed-dependent scale of disagreement with the four-tick planned speed, not calibrated uncertainty about ground-truth safety.
We set $c_0{=}4$\,m, $t_r{=}0.5$\,s and $\kappa{=}6$ on 11{,}309 frames held out from exit-head training but seen by the backbone and used to calibrate the rule.
A clearance event is a frame in which the $K$-tick plan passes within 2.5\,m of a road user while the $T$-tick plan keeps at least 1\,m more distance.
The selected thresholds trigger continuation for all 28 clearance events in this calibration set and for 24\% of its frames, compared with approximately \tubeFull\% in closed-loop evaluation (\supp{Threshold sensitivity}); a continuation persists only for the current frame (no hold).

\section{Experiments}
\label{sec:experiments}

\subsection{Setup}
\paragraph{Data and benchmark.}
We train on the TransFuser dataset~\cite{chitta2023transfuser} (226k expert frames in CARLA 0.9.10~\cite{dosovitskiy2017carla}, all eight towns) and evaluate on Longest6~\cite{chitta2023transfuser}: 36 long routes in towns 1--6 with dense traffic, adversarial scenarios and a different weather and daylight condition per route.
We report driving score (DS), route completion (RC) and infraction score (IS), averaged over routes, and infractions per km~\cite{chitta2023transfuser}, for one trained model under three CARLA traffic-manager seeds, which change the behaviour of all other road users.
A PID controller converts the waypoints into controls at 10\,Hz; the agent keeps the released agent's creep heuristic for long stops, as in the released-checkpoint comparison.

\paragraph{Implementation details.}
We train \ours with surrogate gradients (arctangent for binary and ternary neurons, straight-through for I-LIF) on the TransFuser data and losses from an ImageNet-initialized camera encoder, calibrating the firing thresholds of layers initialized from non-spiking weights once; as TransFuser, we use AdamW with learning rate $10^{-4}$ ($10\times$ lower at epochs 30 and 40), 41 epochs, batch size 48 on two GPUs, bf16 and gradient clipping at 1.0.
The exit head is trained for 60 epochs with AdamW ($10^{-4}$) on cached features of the frozen network (every 20th route held out).

\paragraph{Energy estimation.}
\label{sec:energy}
We count the operations of every convolution and linear layer with forward hooks on 48 frames.
Layers with real-valued inputs (input convolutions, GRU) cost multiply-accumulates (MACs), layers with spiking inputs one accumulate (AC) per synapse and spike (an integer spike $s$ counts as $s$ ACs); in attention, $QK^\top$ costs one AC per pair of nonzero ternary entries, and $AV$ one MAC per product with fractional exponents (\cref{eq:bitshift}) or one shift-and-add, counted as an AC, with exact powers of two (\cref{eq:shiftmax_scaled}).
\emph{Compute} energy uses $E_\mathrm{MAC}{=}4.6$ and $E_\mathrm{AC}{=}0.9$\,pJ (32-bit, 45\,nm~\cite{horowitz2014energy}); \emph{compute + memory} adds neuron updates and on-chip SRAM accesses (5\,pJ per 32-bit word, 4-bit spikes) under ideal and under no data reuse~\cite{lemaire2022analytical,dampfhoffer2023snns} (\supp{Energy accounting}).
Energies are per frame of the driving path (backbone without auxiliary decoders, plus GRU), counted identically for all networks; adaptive energies include the detection head after two ticks and the gate on every frame (1.17\,mJ).

\paragraph{Baselines.}
We compare with the Longest6 results reported for TransFuser~\cite[Tab.~5]{chitta2023transfuser} (single model and three-model ensemble, with the creep-only safety heuristic that our agent also uses), whose architecture we follow apart from the spiking computation, batch instead of layer normalization, RegNetX instead of RegNetY encoders, no dropout and bilinear upsampling (\supp{Neuron configuration}). As a controlled baseline, we run the released TransFuser checkpoint through our pipeline (CARLA 0.9.10.1, unmodified leaderboard, same routes and seeds).

\subsection{Main results}
\label{sec:exp_main}
\begin{table*}[t]
\centering
\small
\setlength{\tabcolsep}{3.2pt}
\begin{tabular}{@{}l c ccc c cc@{}}
\toprule
 & & \multicolumn{3}{c}{Longest6 (36 routes)} & & \multicolumn{2}{c}{Energy / frame (mJ)} \\
\cmidrule(lr){3-5} \cmidrule(l){7-8}
Method & Spiking & DS $\uparrow$ & RC $\uparrow$ & IS $\uparrow$ & Ticks & Compute & Compute + memory \\
\midrule
TransFuser~\cite{chitta2023transfuser}, single model & \xmark & 42.51{\scriptsize$\pm$2.49} & 91.01{\scriptsize$\pm$0.83} & 0.46{\scriptsize$\pm$0.02} & -- & -- & -- \\
TransFuser~\cite{chitta2023transfuser}, ensemble of 3 & \xmark & 47.30{\scriptsize$\pm$5.72} & 93.38{\scriptsize$\pm$1.20} & 0.50{\scriptsize$\pm$0.06} & -- & -- & -- \\
TransFuser, released checkpoint, our pipeline & \xmark & 42.0{\scriptsize$\pm$4.4} & 81.2{\scriptsize$\pm$4.2} & 0.55{\scriptsize$\pm$0.07} & -- & -- & -- \\
Ours: spiking TransFuser ($T{=}4$) & \cmark & 44.8{\scriptsize$\pm$5.1} & 80.5{\scriptsize$\pm$5.6} & 0.56{\scriptsize$\pm$0.06} & 4.00 & 28.4 & 32.7 \\
Ours: + path-tube adaptive ticks & \cmark & 44.1{\scriptsize$\pm$2.7} & 83.3{\scriptsize$\pm$4.9} & 0.55{\scriptsize$\pm$0.03} & 2.76 & 20.6 & 23.6$^\dagger$ \\
\bottomrule
\end{tabular}
\caption{\textbf{Closed-loop results on Longest6.} Ours: one trained model, mean{\scriptsize$\pm$}std over 3 CARLA traffic seeds. TransFuser: reported values~\cite[Tab.~5]{chitta2023transfuser} with the creep-only heuristic of our agent, mean{\scriptsize$\pm$}std over 3 evaluations. The released checkpoint (training seed 1) is also evaluated with our agent and simulator setup on the same 3 traffic seeds as ours. Energy per frame of the driving path (\cref{sec:energy}). Energy is unreported for the published and released TransFuser checkpoints without matching profiles; the dense RegNetX energy reference is identified separately in \cref{tab:energy}. $^\dagger$Subtotal excluding the memory accesses of the detection head that the adaptive rule runs after two ticks.}
\label{tab:main}
\end{table*}

\emph{Reported \vs released.} The route completion reported for TransFuser (91.0 single, 93.4 ensemble; \cref{tab:main}) is higher than that of any network in our pipeline: on the same routes and traffic seeds, the released checkpoint reaches \DSoff\ DS, \RCoff\ RC and \ISoff\ IS, close to the RC of \ours (\RCbase), and is blocked as often (\offBlock\ \vs \baseBlock\ per km; reported 0.10, \supp{Route outcomes and blocking}).
The matched evaluation suggests a substantial pipeline effect but does not isolate the cause of the gap to the reported values.
Paired over \pairOffN\ route runs, \ours differs from the released checkpoint by \pairOffDS\ DS ([\pairOffDSLo, \pairOffDSHi]) and \pairOffRC\ RC, with fewer vehicle collisions (\baseVeh\ \vs \offVeh\ per km): a comparable driving score, not a ranking.
\emph{Energy.} \ours needs an estimated \Ebase\,mJ of compute per frame, $\annOverBase\times$ less than a dense counterpart of the same architecture (RegNetX encoders) under the same operation-cost model; the released checkpoint (RegNetY encoders) was not profiled.
With adaptive ticks, it runs all four ticks on \tubeFull\% of the frames and needs \Etube\,mJ ($-\tubeSaving\%$) at \DStube\ DS and \RCtube\ RC.

\paragraph{Exact bit shifts.}
Rounding the trained exponents of \cref{eq:bitshift} leaves the offline loss on 384 frames unchanged (0.6113 \vs 0.6116), and training \cref{eq:shiftmax_scaled} from scratch reaches the training losses of the fractional model.
At fixed $T{=}4$ on all 36 routes and three traffic seeds, it reaches \exDS\ DS (std \exDSsd\ across seeds), against \frDS\ (std \frDSsd) for the fractional model: paired over the same route runs, the difference is \exDiff\ DS (95\% CI [\exDiffLo, \exDiffHi]), consistent with no difference, at a higher route completion (\exRC\ \vs \frRC; \exRCDiff, [\exRCDiffLo, \exRCDiffHi]).
Per-seed results and those for rounding and fine-tuning are in \supp{Exact base-2 attention}.
Integer exponents lower the estimated compute to \EbaseInt\,mJ (counted on the fractional checkpoint with rounded exponents, not profiled on this checkpoint); all other results use fractional exponents, whose attention multiplications cost 14\% of the energy.

\paragraph{Variance.}
On matched (route, seed) runs with routes as bootstrap clusters, the adaptive model differs from the fixed one by \pairDS\ DS (95\% CI [\pairDSLo, \pairDSHi]), \pairRC\ RC and \pairColl\ collisions per km ([\pairCollLo, \pairCollHi]) over \pairN\ runs: consistent with no difference, but a loss of up to 7 DS cannot be excluded (one-sided 95\% bound \pairDSLoOne); we therefore report similar observed means, not equal driving performance.

\subsection{Energy}
\label{sec:exp_energy}
\begin{table}[t]
\centering
\scriptsize
\setlength{\tabcolsep}{2.2pt}
\begin{tabular}{@{}lcccccc@{}}
\toprule
 & MAC & AC & Comp. & \multicolumn{3}{c}{Compute + memory (mJ)} \\
\cmidrule(l){5-7}
Model & (G) & (G) & (mJ) & reuse & reuse, 32\,kB & no reuse \\
\midrule
Dense counterpart (RegNetX) & 34.28 & 0.0 & 157.7 & 158.5 & 159.3 & 500.8 \\
Ours, $T{=}4$ & 1.35 & 24.7 & 28.4 & 32.7 & 36.5 & 150.4 \\
Ours, $K{=}2$ exit & 0.68 & 12.1 & 14.0 & 16.1 & 18.1 & 73.7 \\
Ours, $T{=}4$, int.\ exp.$^\ddagger$ & 0.51 & 25.6 & 25.4 & 29.6 & 33.5 & 147.7 \\
Ours, $K{=}2$, int.\ exp.$^\ddagger$ & 0.26 & 12.5 & 12.5 & 14.6 & 16.5 & 72.3 \\
\bottomrule
\end{tabular}
\caption{\textbf{Energy per frame of the driving path.} Compute: $E_\mathrm{MAC}{=}4.6$\,pJ, $E_\mathrm{AC}{=}0.9$\,pJ. Compute + memory adds neuron updates and 32-bit SRAM accesses ($E_\mathrm{mem}{=}5$\,pJ for 8\,kB, 10\,pJ for 32\,kB) under two scenarios of our on-chip memory model, ideal data reuse and no reuse (off-chip traffic and routing are not modeled); see \cref{sec:energy}. Dense counterpart: our architecture with dense MACs, not a profiled released checkpoint. $^\ddagger$Shared operation-model estimate for integer exponents, counted on the fractional checkpoint with rounded exponents; not profiled on the trained Shiftmax checkpoint.}
\label{tab:energy}
\end{table}

Most of the SNN's compute energy comes from accumulations (24.7\,G ACs at $T{=}4$; \cref{tab:energy}).
Under ideal data reuse, memory adds 4.2\,mJ (\EmemBase\,mJ in total, $\memRatioBase\times$ the dense counterpart), since the SNN reads its weights and updates its membrane potentials in every tick.
Without reuse, memory dominates both networks (150 \vs 501\,mJ) and the advantage shrinks from $5.5\times$ to $3.3\times$, so the savings depend on a dataflow with weight reuse~\cite{dampfhoffer2023snns}.
The exit head, the gate and the attention row maxima add less than 0.05\,mJ; with 8-bit arithmetic, the estimated saving of the fractional model at $T{=}4$ is $3.5$--$5.4\times$ (\supp{Energy accounting}).

\subsection{Ablations}
\label{sec:exp_ablations}
\label{sec:exp_exit}
\begin{table}[t]
\centering
\scriptsize
\setlength{\tabcolsep}{2.4pt}
\begin{tabular}{@{}lcccc@{}}
\toprule
 & \multicolumn{2}{c}{Waypoint error (rel.)} & \multicolumn{2}{c}{DS (6 routes)} \\
\cmidrule(lr){2-3} \cmidrule(l){4-5}
Exit training & $T{=}4$ & $K{=}2$ & $T{=}4$ & $K{=}2$ \\
\midrule
None (base GRU, 2 ticks) & 1.00 & 8.79 & 75.9 & -- \\
Fine-tune, two exits & 1.02 & 1.25 & 50.6 & 51.7 \\
Every-exit training & 1.23 & 1.28 & 66.0 & -- \\
\textbf{Frozen + exit head (ours)} & \textbf{1.00} & \textbf{1.19} & \textbf{75.9} & 41.5 \\
\bottomrule
\end{tabular}
\caption{\textbf{Training the exit.} Waypoint L1 error relative to the base network's $T$-tick error and closed-loop DS at fixed $T{=}4$ and $K{=}2$. Offline ratios are relative to the base network on each evaluation subset; subsets differ across training strategies (no exit training: 11{,}309 frames held out from exit-head training; fine-tuning: 384 frames; every-exit training and our exit head: 1{,}536 frames). Closed-loop screening uses the same six route IDs and traffic seed 0, with one run per configuration.}
\label{tab:exit}
\end{table}

\begin{table}[t]
\centering
\scriptsize
\setlength{\tabcolsep}{2.1pt}
\begin{tabular}{@{}lccccc@{}}
\toprule
\multicolumn{6}{@{}l}{\textbf{(a) Ticks $T$ of the trained network}, relative to the non-spiking TransFuser} \\
 & Wp. & Det. & BEV & Total & mJ \\
\midrule
Non-spiking & \lsAnnAbsWp & \lsAnnAbsHeat & \lsAnnAbsBev & \lsAnnAbsTotal & --$^\ast$ \\
SNN, $T{=}4$ & \lsAnnFourWp\% & \lsAnnFourHeat\% & \lsAnnFourBev\% & \lsAnnFourTotal\% & 28.4 \\
SNN, $T{=}2$ & \lsAnnTwoWp\% & \lsAnnTwoHeat\% & \lsAnnTwoBev\% & \lsAnnTwoTotal\% & \EtTwo \\
\midrule
\multicolumn{6}{@{}l}{\textbf{(b) Exit tick $K$} (frozen $T{=}4$ network)} \\
 & $E(K)$ + det. & Max.\ saving & Det.\ loss & Exit head & Brake \\
 & (mJ) & ($p{=}0$) & (rel.) & wp.\ (rel.) & agree \\
\midrule
$K{=}1$ & \phantom{0}7.4 & 74\% & 2.06 & 1.59 & 97.4\% \\
$K{=}2$ & 15.2 & 47\% & 1.31 & 1.22 & 98.6\% \\
$K{=}3$ & 22.6 & 21\% & 1.12 & 1.02 & 99.4\% \\
$T{=}4$ & 28.4 & -- & 1.00 & 1.00 & -- \\
\bottomrule
\end{tabular}
\caption{\textbf{Choice of $T$ and $K$.} (a) Eval-mode losses (waypoints, detection heatmap, BEV, total objective) of the released non-spiking TransFuser and of our SNN trained with $T{=}4$ and $T{=}2$ ticks relative to it, on the same 1{,}536 training frames (\supp{Fit of the trained networks}); closed-loop scores in \supp{Two-tick baselines}. $^\ast$Released checkpoint not profiled; dense RegNetX counterpart: 157.7\,mJ (\cref{tab:energy}). (b) Energy of an exit after $K$ ticks including the detection head, largest possible saving, detection loss of the frozen network (384 frames), and waypoint error and brake agreement of an exit head trained for each $K$ (11{,}309 frames held out from exit-head training and used to calibrate the rule), relative to the $T{=}4$ output.}
\label{tab:tk}
\end{table}

\paragraph{Neurons.}
After 10 epochs on 384 frames, the combined change to I-LIF encoders and decoders, no dropout and bilinear upsampling lowers the waypoint L1 loss from 0.208 (binary neurons) to the non-spiking reference's 0.144, while the total objective remains higher (0.899 \vs 0.834; \supp{Neuron configuration}); these results do not isolate each change.
A configuration combining $D{=}8$ in the camera encoder with integer neurons in the fusion transformers diverged, so the transformers keep ternary and binary ones.

\paragraph{Ticks and exit tick.}
Relative to the non-spiking TransFuser on the evaluated training frames (\cref{tab:tk}a), our SNN has higher waypoint and BEV losses (\lsAnnFourWp\% and \lsAnnFourBev\%) and a lower detection heatmap loss (\lsAnnFourHeat\%; \supp{Fit of the trained networks}); a network trained with $T{=}2$ has a similar waypoint loss (\lsAnnTwoWp\%) and higher heatmap and BEV losses than the four-tick network (\lsAnnTwoHeat\% and \lsAnnTwoBev\%).
In closed loop over three traffic seeds (36 routes each), it reaches \tTwoDS\ DS at \EtTwo\,mJ, against \DStube\ DS at \Etube\,mJ for adaptive ticks and \DSbase\ DS at \Ebase\,mJ for fixed $T{=}4$ (paired against fixed $T{=}4$: \tTwoVsTfour\ DS, 95\% CI [\tTwoVsTfourLo, \tTwoVsTfourHi]; \supp{Two-tick baselines}).
Native two-tick training is therefore a strong option: it drives similarly to adaptive ticks at lower energy, so adaptive ticks offer no advantage over it.
Adaptive ticks on top of the frozen two-tick network (a one-tick exit head trained in the same way) save the same \atTwoSaving\% (\atTwoE\,mJ), but lower its driving score by \atTwoDiff\ DS (95\% CI [\atTwoDiffLo, \atTwoDiffHi]).
They target a different setting: per-frame adaptation of a frozen four-tick backbone that is not retrained (41 epochs on the full training data).
One checkpoint then runs two or four ticks per frame and keeps its four-tick outputs where the rule continues; these detection and BEV outputs are more accurate (above) and make the driving decision more interpretable.
For the exit tick (\cref{tab:tk}b), one tick gives a 59\% higher waypoint error and twice the detection loss of $T{=}4$, and three ticks save at most 21\% after the detection head; $K{=}2$ balances accuracy (exit-head waypoint error +22\%, brake agreement 98.6\%, 11{,}309 calibration frames) and saving (up to 47\%).

\paragraph{Training the exit.}
\Cref{tab:exit} compares fine-tuning the trained network with a distilled 2-tick exit, every-exit training from scratch, and our exit head on the frozen network.
Fine-tuning gives the best fixed-$K{=}2$ score (51.7 \vs 41.5), but both alternatives change the backbone: its $T$-tick waypoint error rises by 2\% and 23\% on the respective offline subsets, and the closed-loop score at $T{=}4$ on six screening routes drops from 75.9 to 50.6 and 66.0 (single runs; Longest6 IDs 0, 2, 3, 4, 5 and 9, picked to mix four routes the base network completed and two it failed on seed~0).

\subsection{Choosing when to stop}
\label{sec:exp_rules}
\begin{figure}[t]
\centering
\includegraphics[width=\linewidth]{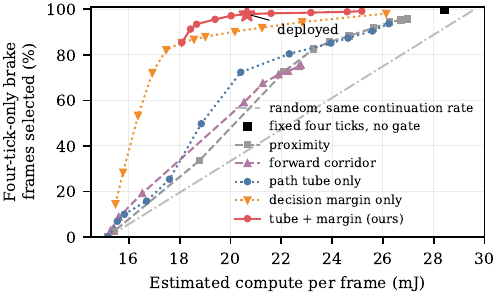}
\vspace{-5mm}
\caption{\textbf{Replay of continuation decisions.} Threshold sweeps replayed on frames logged by the adaptive policy over three traffic seeds. The vertical axis is the fraction of four-tick-only brake frames selected for continuation. The energy axis applies a common detection overhead to every rule; random and margin-only gates could omit that overhead in deployment. The random curve gives expected catch rate at the same continuation fraction. Replay holds the logged trajectory fixed and does not measure the closed-loop driving score of an alternative gate. Star: deployed thresholds; square: fixed four ticks without a gate.}
\label{fig:rule_sweep}
\vspace{-2mm}
\end{figure}

Replaying continuation decisions on frames logged by the adaptive policy, with its trajectory fixed (\cref{fig:rule_sweep}), the deployed rule continues on \swDepFullPct\% of frames and selects \swDepCatch\% of frames where only the four-tick plan would brake.
Random selection at the same rate would select \swCatchRandom\% in expectation.
Within the swept thresholds, proximity and corridor rules do not attain the deployed rule's catch rate.
In separate preliminary closed-loop screening on six routes (single runs; \supp{Stop rules}), proximity scored higher with 68\% four-tick frames, always stopping after two ticks lost 34 DS, and two tested learned-risk settings had lower DS than the geometric rule at comparable or higher estimated energy.

\subsection{When does the adaptive model fail?}
\label{sec:exp_failures}
The per-frame logs contain both plans in every frame.
We call a frame \emph{critical} if only the 4-tick plan would make the controller brake (not a ground-truth hazard).
Over \grRuns\ route runs, \grFlipCrit\ frames are critical, and the rule continues on \grFlipCatch\% of them (\supp{Gate and collision analysis}).
On calibration frames where the gate exits early, both the exit head and the four-tick output have a reported missed-brake rate of \tcMissAdStop\%, with the controller applied to expert waypoints as the reference and their reference-braking frames within the 11{,}309-frame calibration pool as the denominator (\supp{Fit of the trained networks}); these frames were held out from exit-head training but seen by the backbone and used to calibrate the rule, and the diagnostic does not establish equal closed-loop safety.
Grouped into \grFlipEnc\ encounters (runs of consecutive critical frames), \grFlipEncFirst\% are caught on their first frame and \grFlipNeverThree\ remain uncaught for three frames or more; the misses are spread thinly (\grFlipRunsAny\ of \grRuns\ route runs; the five worst hold \grFlipTopFive\%) and occur mostly at speed with detections outside the tube.
Matched fixed-policy runs do not reveal the counterfactual effect of continuation at the same state on the adaptive trajectory.
Among \impAll\ reconstructed impact events, \impAllRule\ had at least one frame in the preceding two seconds where the gate exited early although only the four-tick plan would brake; these counts describe decisions along the adaptive policy's trajectory and do not estimate how many collisions continuation would have prevented.

\section{Limitations and Conclusion}
\label{sec:conclusion}

\paragraph{Limitations.}
Our energy numbers are estimates from operation counts and a memory model, not measurements on neuromorphic hardware; the advantage depends on dataflow, spike representation and memory hierarchy, and the dense reference is our architecture with dense MACs, not a profiled released checkpoint.
The input convolutions and the waypoint GRU remain real-valued, and integer spikes become up to $D{=}4$ binary events on hardware without graded spikes (\supp{Latency}).
We evaluate one trained model per variant under several traffic seeds, only in simulation.
The full-model perception comparisons use backbone-training frames; other offline analyses use the subsets given in their captions, including frames held out from exit-head training but used to calibrate the rule.
Over three traffic seeds, a network trained for two ticks drives similarly at lower energy than adaptive ticks, whose benefit is specific to a frozen four-tick checkpoint; on the two-tick network, adaptive ticks save as much energy but lower the driving score.
The stop rule's catch rate is measured against the four-tick decision, not ground-truth hazards; missed detections cannot trigger its geometric condition, and no head represents stop signs.

\paragraph{Conclusion.}
\ours shows that a camera--LiDAR driving transformer can be made spike-driven in all weight layers except the input convolutions and the waypoint GRU, with base-2 attention, at a driving score comparable to the released TransFuser in the same pipeline and lower estimated compute energy than the dense RegNetX reference.
Adaptive ticks lower the estimated compute of this four-tick network by another quarter without retraining its backbone, at a similar observed mean driving score.

\section*{LLM Usage Statement}
We used Claude, a large language model developed by Anthropic, through Claude Code, Anthropic's agentic coding tool, throughout this work.

\emph{Code and experiments.} Claude modified most of the implementation of the spiking network variants, contributed to the training and evaluation code, and wrote the CARLA closed-loop evaluation scripts. It also wrote the scripts that compute statistics and generate tables and figures from the experiment logs. At the authors' direction, Claude launched and monitored training and closed-loop evaluation runs and helped diagnose training failures, including divergence when Shiftmax was applied to unscaled scores.

\emph{Ideation and analysis.} Claude proposed design and analysis options. The authors selected which options to pursue, directed the corresponding experiments and analyses, and verified the results.

\emph{Manuscript.} Claude edited author-drafted text throughout the manuscript, including the discussion of how the work relates to prior research and the figure captions.

All reported numerical results were computed from the logs of the experiments described in the paper. The authors reviewed all code, results, and manuscript text and take full responsibility for the content.

{
    \small
    \bibliographystyle{ieeenat_fullname}
    \bibliography{refs}
}

\clearpage
\onecolumn
\makeatletter
\let\supp@table\table \let\supp@endtable\endtable \let\supp@figure\figure \let\supp@endfigure\endfigure
\renewenvironment{table}[1][]{\supp@table[!htbp]}{\supp@endtable}
\renewenvironment{table*}[1][]{\supp@table[!htbp]}{\supp@endtable}
\renewenvironment{figure}[1][]{\supp@figure[!htbp]}{\supp@endfigure}
\renewenvironment{figure*}[1][]{\supp@figure[!htbp]}{\supp@endfigure}
\makeatother
\renewcommand{\topfraction}{0.9}\renewcommand{\bottomfraction}{0.8}\renewcommand{\textfraction}{0.07}\renewcommand{\floatpagefraction}{0.75}
\setcounter{topnumber}{3}\setcounter{bottomnumber}{3}\setcounter{totalnumber}{5}
\setcounter{table}{0}\setcounter{figure}{0}\setcounter{equation}{0}
\renewcommand{\thetable}{S\arabic{table}}
\renewcommand{\thefigure}{S\arabic{figure}}
\renewcommand{\theequation}{S\arabic{equation}}
\raggedbottom
\begin{center}
{\Large \bf Supplementary Material\par}
\vspace{1.2em}
\end{center}
\appendix
\section{Exit training details}
\label{sec:supp_anytime}
The main paper (\cref{tab:exit}) compares three ways to obtain waypoints after $K{=}2$ of the $T{=}4$ ticks.
In all three, a GRU waypoint decoder reads the fused features averaged over the first two ticks; they differ in which parameters are trained and whether the $T$-tick output may change.

\paragraph{Fine-tuning with a two-tick exit.}
We continue training the trained network for four more epochs with two outputs: its usual $T$-tick output and an additional exit after two ticks.
The loss has three parts: the ground-truth losses of the $T$-tick output; a distillation term that keeps the $T$-tick outputs close to those of the network before fine-tuning (weight 1.0); and, for the exit, ground-truth losses and distillation from the $T$-tick outputs of the network before fine-tuning (exit weight 0.5; waypoint distillation 2.0, perception distillation 1.0 with temperature 2, planned-speed matching 1.0).
To limit how much the exit changes the shared layers, its gradient into the backbone is scaled by 0.3.
The learning rate is $10^{-5}$ for the first three epochs and $10^{-6}$ for the last, the final rates of the original schedule; we keep the epoch with the lowest exit error among those whose $T$-tick error stays within 5\% of the original network.

\paragraph{Every-exit training from scratch.}
A second network is trained from scratch with the full schedule and an exit after every tick ($K{=}1,2,3$), each with its own waypoint head and distilled from the network's own $T$-tick output (without gradient through the target); the exits' gradient into the backbone is again scaled by 0.3.
Its exits agree closely with its $T$-tick output (99.3\% brake agreement at $K{=}2$), but its $T$-tick waypoint error is 23\% higher than that of the network trained without exits.
Lowering the exits' gradient scale to 0.1 from epoch 30 on does not close this gap ($T$-tick waypoint error 0.0716, against 0.0721 with scale 0.3 and 0.0588 without exits), so the loss of accuracy arises early in training.

\paragraph{Separate exit head on the frozen network (ours).}
The trained network is frozen, and only the exit head is trained: a copy of its GRU waypoint decoder, initialized from it, applied to the fused features averaged over the first two ticks.
Its loss is the L1 error to the ground-truth waypoints, plus the L1 error to the frozen network's $T$-tick waypoints and the difference of the two planned speeds (weight 1 each).
We compute the features once for all training frames (214{,}806 frames, with every 20th route, 11{,}309 frames, held out for validation and for calibrating the stop rule) and train the head for 60 epochs with AdamW (learning rate $10^{-4}$).
Because the network itself is not changed, its $T$-tick output is exactly that of the original network.

\paragraph{Closed-loop comparison.}
With the same stop rule (continue to four ticks when an object is within 15\,m), the every-exit network driving with its own two-tick exit reached 49.1 DS, against 86.1 for the frozen network with our exit head, on the six screening routes (routes 0, 2, 3, 4, 5, 9; traffic seed 0).
These are single runs on few routes and do not establish a ranking.

\section{Neuron configuration}
\label{sec:supp_neurons}
\Cref{tab:neurons} replaces binary LIF neurons step by step by I-LIF ($D{=}4$, $\beta{=}0.25$), evaluated after 10 epochs on 384 frames of the training data (eval mode). Two steps also removed dropout and switched to bilinear upsampling, so the table does not isolate the contribution of each change. The final configuration matches the non-spiking reference's waypoint loss (0.144), while its total objective remains higher (0.899 \vs 0.834).

\begin{table}[t]
\centering
\small
\setlength{\tabcolsep}{4pt}
\begin{tabular}{@{}lcc@{}}
\toprule
Neurons (10 epochs) & Total loss $\downarrow$ & Waypoint L1 $\downarrow$ \\
\midrule
Non-spiking reference & 0.834 & 0.144 \\
\midrule
Binary LIF everywhere & 1.605 & 0.208 \\
+ I-LIF in the LiDAR encoder & 1.468 & 0.174 \\
+ I-LIF in the camera encoder$^\dagger$ & 1.432 & 0.162 \\
+ I-LIF in the decoders and heads$^\ddagger$ & \textbf{0.899} & \textbf{0.144} \\
\bottomrule
\end{tabular}
\caption{\textbf{Why integer neurons.} Eval-mode losses after 10 epochs on 384 frames of the training data (TransFuser has no validation split) when binary LIF neurons are replaced step by step by I-LIF ($D{=}4$, $\beta{=}0.25$). $^\dagger$also no dropout; $^\ddagger$also bilinear upsampling.}
\label{tab:neurons}
\end{table}

\section{Energy accounting}
\label{sec:supp_energy}
\paragraph{Compute.}
We count operations by recording the input and output of every convolution and linear layer during inference on 48 frames.
A layer whose input is real-valued (camera image, LiDAR histogram, time-averaged readouts, GRU) costs dense MACs; a layer whose input consists of integer spikes $s\in\{0,\dots,D\}$ or ternary spikes costs $\sum|s|$ times its fan-out in ACs, \ie an I-LIF spike of value $k$ counts as $k$ additions.
In base-2 attention, $QK^\top$ of ternary spikes costs one AC per nonzero product, and $AV$ costs one shift-and-add per weight and channel with integer exponents (counted as one AC) and one MAC with fractional exponents.
Per-tick layers are counted per tick, so an exit after $K$ ticks costs the sum over $t\le K$ plus the per-frame parts.
Batch normalization, including TokenBN and the normalization after $AV$, is affine per channel and folds into the preceding weights or into a per-channel threshold and offset of the following LIF neuron (rescaling its membrane potential).
\Cref{tab:energy_items} adds the parts that this per-layer count does not cover.

\begin{table}[t]
\centering
\small
\setlength{\tabcolsep}{4pt}
\begin{tabular}{@{}lcc@{}}
\toprule
Item (mJ / frame) & Fractional & Integer \\
\midrule
Driving path, ticks 1--2 & 14.005 & 12.469 \\
Driving path, ticks 3--4 $\times\,p$ & 5.483 & 4.907 \\
Detection head + top-down, $K{=}2$ & 1.174 & 1.176 \\
Exit head & 0.001 & 0.001 \\
Gate & $<$0.001 & $<$0.001 \\
Attention row max., clip, $1/\sqrt{d}$ & 0.039 & 0.039 \\
\midrule
Total & 20.70 & 18.59 \\
\bottomrule
\end{tabular}
\caption{\textbf{Itemized compute energy} of the adaptive model per frame ($p{=}0.38$ of the frames continue to four ticks; 45\,nm, 32-bit). Batch normalizations fold into weights or per-channel thresholds at inference. The attention bookkeeping counts the row maximum, the subtraction and clipping as additions and the $1/\sqrt{d}$ scaling as one multiplication per score (an upper bound).}
\label{tab:energy_items}
\end{table}

\paragraph{Memory.}
Each 32-bit word read from or written to an 8\,kB on-chip SRAM costs $E_\mathrm{mem}{=}5$\,pJ (10\,pJ per 64 bit~\cite{horowitz2014energy}; $2\times$ for 32\,kB as a sensitivity); spikes are stored in 4 bits ($\frac18$ word).
Under \emph{ideal reuse}, every layer reads each weight and each input element once and writes each output once, per frame for the ANN and per tick for the SNN.
Under \emph{no reuse}, every MAC of the ANN reads its weight and its input (2 words), and every synaptic event of the SNN (a nonzero spike times its fan-out) reads its weight and $\frac18$ word for the spike.
Both bounds add, per neuron and tick, a read and write of the 32-bit membrane potential, a spike write and the neuron update (integrate and compare, 2 ACs; the leak $\beta{=}0.25$ is a shift).

\paragraph{Number formats.}
\Cref{tab:energy_format} repeats the compute estimate for other arithmetic. The relative cost of an addition grows when multiplications become cheap, so the advantage of the SNN shrinks with 8-bit integers and 32-bit accumulators, but remains $3.5$--$5.5\times$.

\begin{table*}[t]
\centering
\small
\setlength{\tabcolsep}{4pt}
\begin{tabular}{@{}lcccc@{}}
\toprule
mJ / frame (ratio) & FP32 (paper) & FP16 & INT8, 32-b accumulators & INT8, 16-b accumulators \\
\midrule
Non-spiking TransFuser & 157.69 & 51.42 & 10.28 & 8.57 \\
Ours fractional, $T{=}4$ & 28.78 (5.5$\times$) & 12.06 (4.3$\times$) & 2.91 (3.5$\times$) & 1.59 (5.4$\times$) \\
Ours integer, $T{=}4$ & 25.74 (6.1$\times$) & 11.16 (4.6$\times$) & 2.75 (3.7$\times$) & 1.43 (6.0$\times$) \\
Ours integer, adaptive & 17.63 (8.9$\times$) & 7.64 (6.7$\times$) & 1.88 (5.5$\times$) & 0.98 (8.8$\times$) \\
\bottomrule
\end{tabular}
\caption{\textbf{Number formats.} Compute energy of the driving path including neuron updates, and the saving relative to the non-spiking architecture, for different arithmetic (45\,nm~\cite{horowitz2014energy}; MAC = multiplication + addition, AC = addition at the accumulator width). The adaptive row includes the 2-tick part only for the driving path (see \cref{tab:energy_items} for the heads).}
\label{tab:energy_format}
\end{table*}

\paragraph{Non-spiking reference.}
The operations of the non-spiking TransFuser are counted on the same architecture with RegNetX-3.2GF encoders, trained with our code (batch size 48 on two GPUs, AdamW with learning rate $10^{-4}$, lowered to $10^{-5}$ after epoch 15 when training became unstable); the count depends only on the architecture. As closed-loop scores of TransFuser vary strongly between training runs~\cite{jaeger2023hidden} and this run reaches 34.5 DS (seed 0), all driving comparisons use the published numbers and the released checkpoint~\cite{chitta2023transfuser}.

\section{Threshold sensitivity of the path-tube rule}
\label{sec:supp_sensitivity}
The rule has four parameters: the scale $\sigma(v^*)$ of the speed error of the exit head (a binned standard deviation on held-out frames) and the thresholds $c_0$, $t_r$ and $\kappa$, which we set by hand on the held-out frames of the training routes (every 20th route) and did not tune in closed loop.
\Cref{tab:tube_sensitivity} varies one threshold at a time on these frames.
The default is not a sharp optimum: each threshold trades the share of frames at four ticks smoothly against missed slow-down events.
Clearance events are rare offline (28 frames) and are caught by every tube radius of at least 2\,m, so this criterion does not distinguish the settings; without the tube term, the margin alone misses 86\% of them.
The table also reports the brake-flip events used in closed loop (\cref{sec:supp_collisions}), which the default rule catches far better than slow-downs.

\begin{table}[t]
\centering
\footnotesize
\setlength{\tabcolsep}{2.5pt}
\begin{tabular}{@{}lcccccc@{}}
\toprule
 & & & & \multicolumn{3}{c}{Events missed (\%)} \\ \cmidrule(l){5-7}
Thresh. & Value & 4-tick & mJ & Clear. & Slow & Flip \\
\midrule
Default & -- & 24.1 & 18.7 & 0.0 & 25.0 & 4.9 \\
\midrule
$c_0$ (m) & 0 & 10.5 & 16.7 & 17.9 & 47.2 & 13.4 \\
$c_0$ (m) & 2 & 16.5 & 17.6 & 0.0 & 36.1 & 9.8 \\
$c_0$ (m) & 3 & 20.7 & 18.2 & 0.0 & 31.2 & 8.5 \\
$c_0$ (m) & 5 & 28.0 & 19.2 & 0.0 & 22.9 & 4.9 \\
$c_0$ (m) & 6 & 33.7 & 20.0 & 0.0 & 21.5 & 3.7 \\
$c_0$ (m) & 8 & 41.2 & 21.1 & 0.0 & 18.8 & 2.4 \\
$t_r$ (s) & 0 & 19.3 & 18.0 & 0.0 & 31.9 & 9.8 \\
$t_r$ (s) & 0.25 & 21.8 & 18.3 & 0.0 & 28.5 & 8.5 \\
$t_r$ (s) & 0.75 & 26.3 & 19.0 & 0.0 & 24.3 & 4.9 \\
$t_r$ (s) & 1 & 28.9 & 19.4 & 0.0 & 23.6 & 3.7 \\
$\kappa$ & 0 & 17.3 & 17.7 & 0.0 & 56.9 & 67.1 \\
$\kappa$ & 3 & 19.8 & 18.0 & 0.0 & 35.4 & 15.9 \\
$\kappa$ & 9 & 27.9 & 19.2 & 0.0 & 22.9 & 2.4 \\
$\kappa$ & 12 & 33.1 & 20.0 & 0.0 & 20.1 & 2.4 \\
\bottomrule
\end{tabular}
\caption{\textbf{Threshold sensitivity} of the path-tube rule on 11{,}309 held-out frames (182 routes). One threshold is varied at a time (default $c_0{=}4$\,m, $t_r{=}0.5$\,s, $\kappa{=}6$). Clearance: the 2-tick plan comes within 2.5\,m of a road user while the 4-tick plan keeps at least 1\,m more; slow-down: the 4-tick plan is at least 0.5\,m/s slower or stops and the 2-tick plan does not; brake flip: only the 4-tick plan makes the controller brake (the closed-loop definition of \cref{tab:gate_routes}). Frames at 2\,Hz from the expert's drives.}
\label{tab:tube_sensitivity}
\end{table}

\section{Exact base-2 attention}
\label{sec:supp_int}
With fractional exponents, the attention weights $2^{x}$ ($x$ real) still require a multiplication with the values.
Rounding $x$ to an integer makes every weight an exact power of two, so $AV$ becomes shift-and-add.
\Cref{tab:supp_int} compares four ways to obtain such a model with the fractional one.
\emph{Rounded at inference:} the trained weights are kept and the exponents are rounded only at test time; the validation loss is unchanged (0.6113 \vs 0.6116) and 99.5\% of the brake decisions agree with the fractional model offline, yet the closed-loop driving score drops, especially with adaptive ticks, where the exit head and $\sigma$ were fitted to the fractional network.
\emph{Fine-tuned:} four epochs at learning rate $10^{-5}$ with rounded exponents in the forward pass and a straight-through gradient, followed by a refitted exit head and $\sigma$; the offline losses stay at the level of the fractional model (0.6085, brake agreement 99.2\%), but the closed-loop score does not recover, so we stopped these runs early.
Offline agreement is thus a poor predictor of closed-loop driving for this change: small differences in the plan accumulate over a route.
These two variants keep \cref{eq:bitshift}, \ie weights relative to the row maximum without normalization, and only round the exponents of a network trained with fractional ones.

\begin{figure*}[t]
\centering
\includegraphics[width=0.85\linewidth]{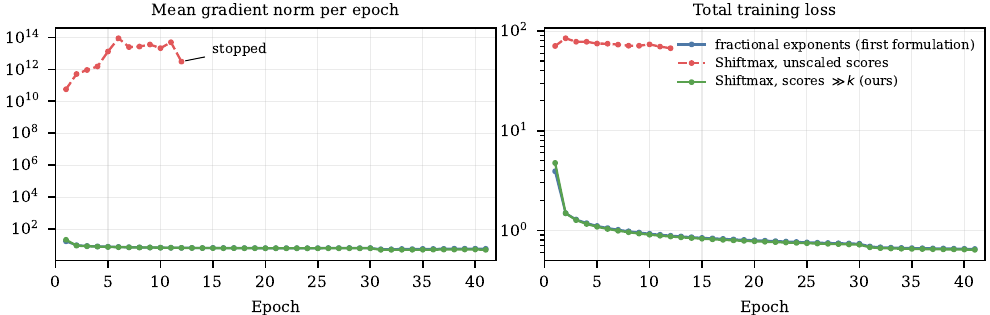}
\caption{\textbf{Training exact base-2 attention from scratch.} Mean gradient norm (before clipping) and total training loss per epoch, log scale. Shiftmax on the unscaled integer scores~\cite{wang2025bipolar} diverges in the first epoch and was stopped after \smEpUnLast\ epochs; shifting the scores by $k$ bits ($2^k \approx \sqrt{d}$) with the normalized gradient (\cref{eq:shiftmax_scaled}) trains like the fractional formulation. Same recipe for all runs (41 epochs, effective batch 48, learning rate $10^{-4}$ decayed at epochs 30 and 40).}
\label{fig:shiftmax_training}
\end{figure*}

\emph{Shiftmax on unscaled scores, from scratch.}
Rounding $m/\sqrt{d}$ merges 5--16 neighbouring score levels into one weight level (head dimensions 24--252), which may explain the loss.
Shiftmax~\cite{wang2025bipolar} avoids this by not scaling the integer scores and normalizing each row by a power of two, $A_{ij} = 2^{M_{ij} - \gamma_i}$ with $M = QK^\top$ and $\gamma_i = \lceil \log_2 \sum_{j'} 2^{M_{ij'}} \rceil$, treating $\gamma$ as a constant in the backward pass.
Trained from scratch with the recipe of the fractional model, this variant diverged in the first epoch: the mean gradient norm was \smGradUnOne\ (fractional: \smGradFracOne) and rose to \smGradUnMax, and the training loss was still \smLossUnLast\ after \smEpUnLast\ epochs (fractional: \smLossFracTwelve), so we stopped it (\cref{fig:shiftmax_training}).
Measuring the gradient norm at the input and output of each attention sublayer locates the problem in the attention: at initialization, the gradient passed back through one attention sublayer of the deepest fusion transformer grows by a factor of up to \smGainUnInit, whereas it shrinks to \smGainFracInit\ with fractional exponents; after one epoch, the four blocks of the deepest and second-deepest fusion transformers amplify it by \smGainUnTFour\ and \smGainUnTThree, while the gradients of the heads keep their usual magnitude.
We see two likely causes.
First, without the $1/\sqrt{d}$ the scores of ternary spikes span $\pm d$ (up to $\pm 252$), so $\partial M/\partial Q = K$ is $\sqrt{d}$ times larger than with scaling and a small change of $Q$ or $K$ moves the weights by large factors; the excess compounds over the blocks and is largest where $d$ is largest, consistent with the measured gains.
Second, a constant $\gamma$ makes the backward pass $\partial\mathcal{L}/\partial M = \ln 2\, A \odot g$ with $g = \partial\mathcal{L}/\partial A$, whose row-common component raises all scores of a row together, which the forward pass ignores because $\gamma$ absorbs it; following it inflates $Q$ and $K$.
With global gradient-norm clipping, the exploding attention gradients presumably also shrink the updates of the heads to almost nothing, which would explain why the loss does not recover.

\emph{Shiftmax on shifted scores, from scratch (\cref{eq:shiftmax_scaled}).}
\Cref{eq:shiftmax_scaled} shifts the integer scores right by $k = 2, 3, 3, 4$ bits in the four fusion transformers ($d = 24, 48, 108, 252$), $e = \lfloor M / 2^k \rfloor$, and differentiates the normalizer: the floor passes the gradient straight through, and with $p_{ij} = A_{ij}/\sum_{j'} A_{ij'}$, $\partial\mathcal{L}/\partial e_{ij} = \ln 2\, A_{ij}\big(g_{ij} - \sum_{j'} p_{ij'} g_{ij'}\big)$, the gradient of a base-2 softmax, which has no row-common component.
This removes both causes: at initialization the gain per attention sublayer is \smGainScInit, as with fractional exponents, and the whole training follows the fractional model (\cref{fig:shiftmax_training}), ending at a total loss of \smLossSc\ (fractional \smLossFrac), a waypoint loss of \smWpSc\ (\smWpFrac) and a detection heatmap loss of \smHmSc\ (\smHmFrac).
Like rounding, the shift merges $2^k$ neighbouring score levels, but the network is trained with it instead of being rounded afterwards.
Every weight is an exact power of two, and $\gamma$ adds one accumulation per weight, against $d$ shift-and-adds per weight for $AV$.

\begin{table*}[t]
\centering
\footnotesize
\setlength{\tabcolsep}{3pt}
\begin{tabular}{@{}lcccccc@{}}
\toprule
 & \multicolumn{2}{c}{12 stable routes: DS ($\Delta$ to fractional)} & \multicolumn{2}{c}{36 routes: DS / RC / IS} & \multicolumn{2}{c}{mJ / frame} \\
\cmidrule(lr){2-3} \cmidrule(lr){4-5} \cmidrule(l){6-7}
Attention exponents & Fixed $T{=}4$ & Adaptive & Fixed $T{=}4$ & Adaptive & Fixed & Adaptive \\
\midrule
Fractional (as trained) & 56.8 & 60.9 & 50.6 / 85.6 / 0.60 & 47.3 / 88.6 / 0.56 & 28.4 & 20.7 \\
Integer, rounded at inference & 52.4 (-4.4) & 42.1 (-18.8) & -- & -- & 25.4 & 18.2 \\
Integer, fine-tuned 4 epochs & 30.9 (-21.7, 6/12) & 43.3 (-8.0, 8/12) & -- & -- & 25.4 & 19.3 \\
Shiftmax, unscaled scores, from scratch & \multicolumn{4}{c}{diverged in training (\cref{sec:supp_int})} & 25.4 & -- \\
Shiftmax, scores $\lfloor QK^\top/2^k \rfloor$, from scratch & 46.3 (-10.6) & -- & 45.9 / 84.5 / 0.56 & -- & 25.4 & -- \\
\bottomrule
\end{tabular}
\caption{\textbf{Exact bit-shift attention.} Integer exponents make every attention weight an exact power of two. Closed loop with traffic seed 0 (three seeds for the Shiftmax model in \cref{tab:supp_exact_seeds}); the 12 routes are those on which the fractional model's score varies least across traffic seeds (2, 5, 6, 7, 10, 16, 19, 27, 28, 29, 31, 34), and $\Delta$ is the difference to the fractional model on the same routes. Rows 2--3 use $2^{\mathrm{round}(x)}$ relative to the row maximum without normalization; fine-tuning (4 epochs, learning rate $10^{-5}$, straight-through rounding) was stopped after the routes shown. Rows 4--5 use Shiftmax normalization~\cite{wang2025bipolar} and are trained from scratch with the recipe of the fractional model: on the unscaled integer scores (as in~\cite{wang2025bipolar}) training diverges; on the scores shifted right by $k$ bits ($2^k \approx \sqrt{d}$) with the normalized gradient of \cref{eq:shiftmax_scaled} it trains as the fractional model (\cref{fig:shiftmax_training}). The adaptive models use an exit head and $\sigma$ refitted to each network; adaptive ticks were not run for the Shiftmax model.}
\label{tab:supp_int}
\end{table*}

\paragraph{Exact bit shifts in closed loop over three seeds.}
\Cref{tab:supp_exact_seeds} gives the per-seed results of the three-seed comparison in the main paper.
At fixed $T{=}4$, the exact model reaches \exDS\ DS (per seed \exSeedDS; std \exDSsd) and the fractional model \frDS\ (\frSeedDS; std \frDSsd): paired over the same route runs, the difference is \exDiff\ DS (95\% CI [\exDiffLo, \exDiffHi]), consistent with no difference.
The exact model completes more of each route (\exRC\ \vs \frRC\ RC; \exRCDiff, [\exRCDiffLo, \exRCDiffHi]) at a lower infraction score (\exISDiff, [\exISDiffLo, \exISDiffHi]): per km driven it is blocked less often (\exBlock\ \vs \frBlock) and hits fewer static objects (\exStat\ \vs \frStat), but collides slightly more often with vehicles (\exVeh\ \vs \frVeh), so its higher completion does not raise the driving score.
Its driving score also varies less across the three seeds.

\begin{table*}[t]
\centering
\footnotesize
\setlength{\tabcolsep}{3.5pt}
\begin{tabular}{@{}lccccccc@{}}
\toprule
 & Seed 0 & Seed 1 & Seed 2 & \multicolumn{3}{c}{Mean{\scriptsize$\pm$}std over seeds} & \\
\cmidrule(lr){5-7}
Fixed $T{=}4$ & DS / RC / IS & DS / RC / IS & DS / RC / IS & DS & RC & IS & mJ \\
\midrule
Fractional exponents & 50.6 / 85.6 / 0.60 & 43.4 / 74.4 / 0.59 & 40.6 / 81.5 / 0.49 & 44.8{\scriptsize$\pm$5.1} & 80.5{\scriptsize$\pm$5.6} & 0.56{\scriptsize$\pm$0.06} & 28.4 \\
Exact bit shifts (\cref{eq:shiftmax_scaled}) & 45.9 / 84.5 / 0.56 & 44.6 / 88.7 / 0.51 & 43.1 / 94.4 / 0.46 & 44.5{\scriptsize$\pm$1.4} & 89.2{\scriptsize$\pm$5.0} & 0.51{\scriptsize$\pm$0.05} & 25.4 \\
\midrule
Exact $-$ fractional & \multicolumn{3}{l}{paired over 108 route runs, 95\% CI} & -0.3 [-6.7, +6.1] & +8.7 [+2.8, +15.0] & -0.05 [-0.13, +0.03] & \\
\bottomrule
\end{tabular}
\\[4pt]
\begin{tabular}{@{}lccccccc@{}}
\toprule
Per km driven (seeds 0--2 pooled) & Vehicle collisions & Layout collisions & Pedestrian collisions & Red lights & Stop signs & Blocked & Route timeouts \\
\midrule
Fractional (134\,km) & 1.59 & 0.19 & 0.04 & 0.08 & 0.40 & 0.26 & 0.10 \\
Exact bit shifts (147\,km) & 1.70 & 0.10 & 0.03 & 0.11 & 0.37 & 0.14 & 0.11 \\
\bottomrule
\end{tabular}
\caption{\textbf{Exact bit-shift attention over three traffic seeds.} Fixed $T{=}4$, all 36 Longest6 routes per seed, one trained checkpoint each. Top: per-seed driving score (DS), route completion (RC) and infraction score (IS), their mean and standard deviation over the seeds, the estimated compute energy per frame, and the paired difference with a route-cluster bootstrap (routes resampled, the seeds of a route kept together). Bottom: infractions per km driven. The energy of the exact model is counted on the fractional checkpoint with rounded exponents.}
\label{tab:supp_exact_seeds}
\end{table*}

\section{Stop rules in closed loop and a learned decision head}
\label{sec:supp_dhead}
\Cref{tab:rules} lists the closed-loop screening of stop rules on six routes (single runs) that preceded the full evaluation; \cref{fig:rule_sweep} compares the rule families at equal compute on the logged frames.

\begin{table}[t]
\centering
\small
\setlength{\tabcolsep}{3pt}
\begin{tabular}{@{}lccc@{}}
\toprule
Rule (when to run all 4 ticks) & DS $\uparrow$ & Ticks & mJ \\
\midrule
Fixed $T{=}4$ (base) & 75.9 & 4.00 & 28.4 \\
Fixed $K{=}2$ (exit head only) & 41.5 & 2.00 & 14.0 \\
Proximity: object within 15\,m & 86.1 & 3.35 & 24.9 \\
Corridor ahead & 51.4 & 2.75 & 20.6 \\
Learned risk, $\alpha{=}0.2$ & 69.2 & 3.85 & 28.5 \\
Learned risk, $\alpha{=}0.3$ & 63.0 & 2.85 & 21.3 \\
\textbf{Path tube + decision margin (ours)} & 71.9 & 2.86 & 21.4 \\
\bottomrule
\end{tabular}
\caption{\textbf{Stop rules} in separate preliminary screening on 6 routes of Longest6 (traffic seed 0, single runs, run before and separately from the full evaluation; the path-tube row uses the same checkpoint, exit head and thresholds as the final runs). All rules run on the same frozen network and exit head; only the decision to continue to $T{=}4$ differs.}
\label{tab:rules}
\end{table}

\begin{figure}[h]
\centering
\includegraphics[width=0.5\linewidth]{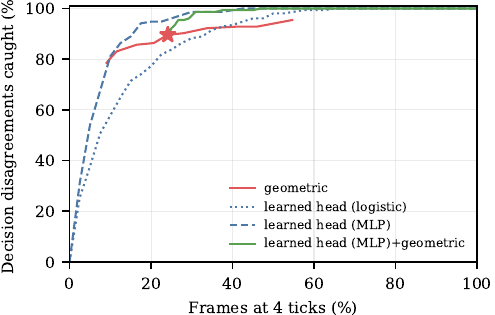}
\caption{\textbf{Learned decision-aware head \vs geometric rule} on held-out frames: share of frames at four ticks against the share of 2-tick/4-tick brake-decision disagreements caught. Star: deployed geometric rule.}
\label{fig:dhead}
\end{figure}

\paragraph{Decision-aware head.}
Instead of geometric conditions, a head can predict directly whether more ticks would change the driving decision.
We train it on the 214{,}806 cached training frames: input the 512 fused features averaged over the first two ticks, the speed, the exit head's planned speed and the decision margin; target $\mathbb{1}[a(\hat{\mathbf{w}}_2) \neq a(\mathbf{w}_4)]$, the controller's brake decision differing between the two plans (\dhBase\% of the held-out frames).
A two-layer MLP reaches an AUC of 0.94 on the 11{,}309 held-out frames and, at the share of frames at which the geometric rule runs four ticks (\dhGeoShare\%), catches \dhMlpDis\% of the disagreements and \dhMlpCrit\% of the critical frames, against \dhGeoDis\% and \dhGeoCrit\% for the geometric rule (\cref{fig:dhead}); a logistic regression does worse than the geometric rule.
These frames come from the expert's drives, on which our offline-calibrated risk rules also looked better than in closed loop, where critical disagreements are about five times more frequent.
The per-frame logs of our closed-loop runs do not contain the network features, so the head cannot be replayed on them; testing it in closed loop is the natural next step.

\section{Fit of the trained networks}
\label{sec:supp_fit}
\Cref{tab:supp_losses} compares all eval-mode losses of our SNN with those of the network trained with $T{=}2$ and of the non-spiking TransFuser (the released checkpoint and our re-training) on the same frames.
The standard TransFuser setting trains on all towns and has no validation split, so these are training frames; the comparison shows how well each network fits the task, not how it generalizes.
The released non-spiking network fits the dense camera outputs much better (depth, semantics, BEV) and plans slightly better, while our SNN's object detection is on par or better.
With two ticks, the SNN keeps its planning accuracy but loses 6--13\% on the detection terms and 7\% on BEV.
\Cref{tab:supp_t2critical} splits the waypoint error by frame type: the gap between $T{=}2$ and $T{=}4$ is similar on all frame types, including frames with a road user near the path and frames in which the expert brakes, so the extra ticks do not improve planning specifically in the frames in which our rule runs them.

\begin{table*}[t]
\centering
\footnotesize
\setlength{\tabcolsep}{3.5pt}
\begin{tabular}{@{}lccccccccc@{}}
\toprule
Network & Waypoints & Det.\ heatmap & Det.\ offset & Det.\ size & Det.\ yaw & BEV & Depth & Semantic & Total \\
\midrule
SNN, $T{=}4$ (ours) & 0.060 & 0.166 & 0.114 & 0.028 & 0.060 & 0.124 & 0.267 & 0.085 & 0.610 \\
SNN, trained with $T{=}2$ & (+1\%) & +13\% & +10\% & +6\% & (+14\%) & +7\% & +4\% & +2\% & +5\% \\
TransFuser, released & -10\% & +16\% & -5\% & +9\% & (+3\%) & -15\% & -25\% & -28\% & -18\% \\
TransFuser, our re-training & +48\% & +32\% & +5\% & +19\% & +91\% & +23\% & -13\% & -16\% & +5\% \\
\bottomrule
\end{tabular}
\caption{\textbf{Fit of the trained networks.} Eval-mode losses of our SNN (first row) and relative change of the other networks on the same 1{,}536 frames (192 batches; lower is better). Values in parentheses: the 95\% bootstrap interval over batches includes zero. TransFuser has no validation split in its standard setting, so these are training frames: the table compares how well each network fits the task, not generalization. Detection: CenterNet heatmap, center offset, box size and yaw class; total: the training objective.}
\label{tab:supp_losses}
\end{table*}

\begin{table*}[t]
\centering
\small
\setlength{\tabcolsep}{4pt}
\begin{tabular}{@{}lcccccccc@{}}
\toprule
 & & \multicolumn{4}{c}{Waypoint L1 to ground truth} & \multicolumn{3}{c}{Missed brakes (\%)} \\
\cmidrule(lr){3-6} \cmidrule(l){7-9}
Frames & Share & $T{=}4$ & $T{=}2$ (rel.\ [95\% CI]) & Adaptive (rel.) & & $T{=}4$ & $T{=}2$ & Adaptive \\
\midrule
All frames & 100\% & 0.057 & 0.060 (1.04 [1.02, 1.06]) & 0.063 (1.10) & & 4.5 & 4.6 & 4.5 \\
Gate fires (4 ticks) & 24\% & 0.095 & 0.098 (1.03 [1.00, 1.07]) & 0.095 (1.00) & & 21.2 & 20.5 & 21.2 \\
Gate stops (2 ticks) & 76\% & 0.046 & 0.048 (1.05 [1.02, 1.07]) & 0.053 (1.17) & & 1.6 & 1.8 & 1.6 \\
Road user near the path & 11\% & 0.080 & 0.082 (1.02 [0.99, 1.06]) & 0.081 (1.01) & & 10.4 & 8.7 & 10.4 \\
Expert brakes while moving & 2\% & 0.161 & 0.161 (1.00 [0.91, 1.09]) & 0.184 (1.15) & & 6.2 & 6.2 & 6.2 \\
Free road & 36\% & 0.057 & 0.060 (1.05 [1.02, 1.09]) & 0.064 (1.12) & & 24.9 & 23.7 & 24.0 \\
\bottomrule
\end{tabular}
\caption{\textbf{Where the extra spike ticks matter.} Plans of the networks trained with $T{=}4$ and $T{=}2$ and of the adaptive model ($T{=}4$ where the path tube fires{,} exit head otherwise) on 11{,}309 frames of 182 routes held out from the exit-head training (training frames of both networks, \cref{sec:supp_fit}). Road user near the path: the expert's waypoints pass within 4\,m of a road user; free road: no road user within 20\,m and no braking. Missed brakes: the controller would brake with the ground-truth waypoints but not with the predicted ones. Intervals: route bootstrap of the $T{=}2$/$T{=}4$ error ratio.}
\label{tab:supp_t2critical}
\end{table*}

\section{Two-tick baselines}
\label{sec:supp_twostep}
\Cref{tab:supp_twostep} gives the per-seed results of the three-seed comparison in the main paper.
The network trained with $T{=}2$ reaches \tTwoDS\ DS at 14.8\,mJ, \tTwoVsTfour\ DS against fixed $T{=}4$ (95\% CI [\tTwoVsTfourLo, \tTwoVsTfourHi]), with a significantly higher route completion; as stated in the main paper, it drives similarly to the four-tick models at about half their energy.

\paragraph{Adaptive ticks on the two-tick network.}
To test whether adaptive ticks also work on top of the two-tick network, we froze it and trained a separate one-tick exit head exactly as for the four-tick network (same data, losses and held-out routes).
Offline, the one-tick exit is as close to its full output as the two-tick exit of the four-tick network: waypoint error \headTwoWp$\times$ that of the two-tick output, mean drift \headTwoDrift\,cm and \headTwoBrake\% brake agreement on the 11{,}309 held-out frames (four-tick network, two-tick exit: 1.22$\times$, 6.5\,cm, 98.6\%), whereas the network's own decoder after one tick agrees with its brake decision on only 56\% of the frames.
With the same rule and thresholds and $\sigma$ refitted to the new head, the second tick runs on \atTwoCont\% of the frames (seeds 0--2: \atTwoContSeeds\%), and the operation count gives $E = \atTwoEexit + p\cdot\atTwoEcont$\,mJ per frame, \ie \atTwoE\,mJ, \atTwoSaving\% less than the fixed two-tick network, the same relative saving as on the four-tick network.
In closed loop, however, its driving score differs from that of the fixed two-tick network by \atTwoDiff\ DS (95\% CI [\atTwoDiffLo, \atTwoDiffHi]) at a similar route completion (\atTwoRC\ \vs \tTwoRC), because of a lower infraction score (\atTwoISDiff, [\atTwoISDiffLo, \atTwoISDiffHi]); against the four-tick models the difference is not significant (\atTwoVsTfour\ DS against fixed $T{=}4$, [\atTwoVsTfourLo, \atTwoVsTfourHi]; \atTwoVsTube\ against adaptive $T{=}4$, [\atTwoVsTubeLo, \atTwoVsTubeHi]).
Per km driven, its vehicle collisions are unchanged (\atTwoVeh\ \vs \tTwoVeh) and it is blocked less often (\atTwoBlock\ \vs \tTwoBlock), but it hits more static objects (\atTwoStat\ \vs \tTwoStat), and its infractions concentrate on a few routes: on route 18 it reaches the same point as the fixed network on every seed (84.8\% of the route) with an infraction score of 0.23--0.39 instead of 0.65--1.00.
Adaptive ticks thus transfer to the two-tick network with the same saving but a larger cost in driving score than on the four-tick network (main paper: \pairDS\ DS); one tick of a spiking network appears too little for some decisions that the rule does not catch (\cref{fig:tick_vis_disagree}).

\begin{table*}[t]
\centering
\footnotesize
\setlength{\tabcolsep}{3.2pt}
\begin{tabular}{@{}lcccccccccc@{}}
\toprule
 & & \multicolumn{3}{c}{DS per seed} & \multicolumn{3}{c}{Mean{\scriptsize$\pm$}std over seeds} & & \multicolumn{2}{c}{Paired $-$ trained with $T{=}2$, fixed} \\
\cmidrule(lr){3-5} \cmidrule(lr){6-8} \cmidrule(l){10-11}
Model & Ticks & s0 & s1 & s2 & DS & RC & IS & mJ & $\Delta$DS [95\% CI] & $\Delta$RC [95\% CI] \\
\midrule
Fixed $T{=}4$ & 4.00 & 50.6 & 43.4 & 40.6 & 44.8{\scriptsize$\pm$5.1} & 80.5{\scriptsize$\pm$5.6} & 0.56 & 28.4 & -2.4 [-9.7, +4.6] & -9.5 [-16.0, -3.5] \\
Adaptive $T{=}4$ (2 or 4 ticks) & 2.76 & 47.3 & 42.7 & 42.5 & 44.1{\scriptsize$\pm$2.7} & 83.3{\scriptsize$\pm$4.9} & 0.55 & 20.6 & -3.1 [-10.5, +4.4] & -6.7 [-11.8, -2.1] \\
Trained with $T{=}2$, fixed & 2.00 & 48.5 & 52.6 & 40.6 & 47.3{\scriptsize$\pm$6.1} & 90.0{\scriptsize$\pm$3.3} & 0.52 & 14.8 & -- & -- \\
Trained with $T{=}2$, adaptive (1 or 2 ticks) & 1.39 & 44.4 & 42.7 & 32.3 & 39.8{\scriptsize$\pm$6.5} & 91.4{\scriptsize$\pm$0.9} & 0.43 & 10.7 & -7.5 [-14.0, -0.8] & +1.4 [-2.4, +5.2] \\
\bottomrule
\end{tabular}
\caption{\textbf{Two-tick baselines} over three traffic seeds (36 routes each). Ticks: mean ticks per frame. Adaptive $T{=}4$: the frozen four-tick network with its two-tick exit head and the path-tube rule (main paper). Adaptive $T{=}2$: the frozen network trained with $T{=}2$, a separately trained one-tick exit head and the same rule and thresholds, $\sigma$ refitted to that head. Energy: estimated compute per frame; for the adaptive models it includes the detections after the exit, which the rule needs. Paired differences use a route-cluster bootstrap (routes resampled, the seeds of a route kept together).}
\label{tab:supp_twostep}
\end{table*}

\section{Outputs after fewer ticks}
\label{sec:supp_tickvis}
\begin{figure*}[t]
\centering
\includegraphics[width=\linewidth,height=0.80\textheight,keepaspectratio]{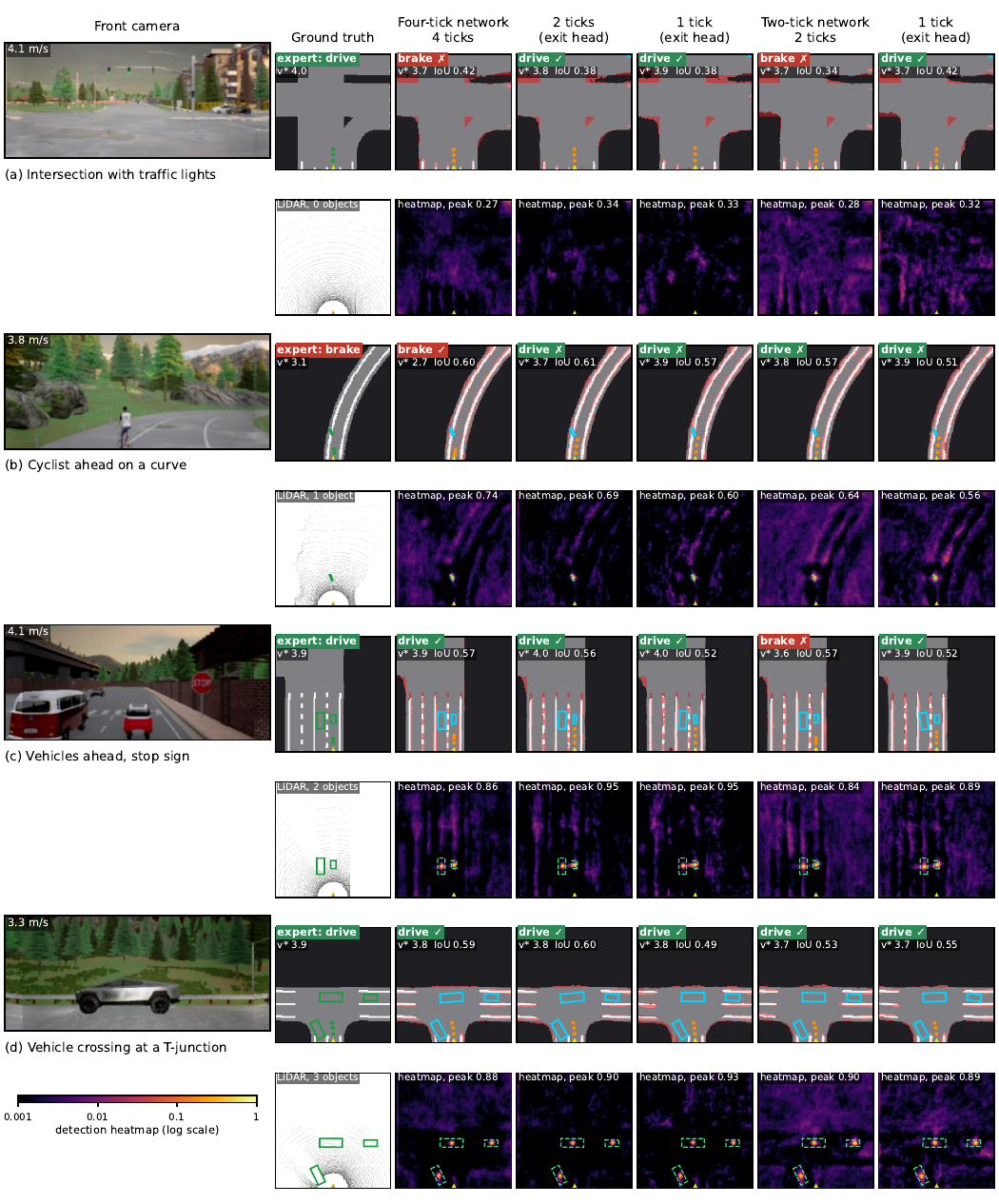}
\caption{\textbf{Outputs after fewer ticks.} Two rows per frame. Columns: front camera with ego speed; ground-truth BEV map, boxes and expert waypoints (green), with the LiDAR (points above ground) and the ground-truth boxes below; the four-tick network after 4, 2 and 1 ticks; the two-tick network after 2 and 1 ticks (exits after $K<T$ ticks use the exit head for the waypoints). Each output panel shows the predicted BEV map (road grey, lane markings white; pixels whose class differs from the ground truth tinted red), detected boxes (cyan), planned waypoints (orange), the controller's decision (``brake'' when the ego speed exceeds $1.1\times$ the planned speed $v^{*}$ or $v^{*}<0.4$\,m/s), marked \ding{51}/\ding{55} against the expert's decision shown in the ground-truth column, the planned speed $v^{*}$ (m/s) and the lane-marking IoU with the ground truth; below each output panel, the detection centre heatmap (probability of an object centre before the 0.3 threshold that gives the boxes, log scale, ground-truth boxes dashed); 32\,m$\times$32\,m, ego at the bottom centre. Frames selected by the fixed rule in \cref{sec:supp_tickvis}; in the third row the four-tick decision, which braked in the batched computation used for the selection, falls just below the threshold when the frame is evaluated alone (speed$/v^{*}=1.06$), a numerical difference at the decision boundary.}
\label{fig:tick_vis}
\end{figure*}

\Cref{fig:tick_vis} shows what the spiking networks perceive and plan when they stop early.
After $K<T$ ticks, the BEV decoder and the detection head average the first $K$ ticks and the waypoints come from the separate exit head, as in the closed loop.
The frames are held out from exit-head training and were selected by a fixed rule rather than by appearance: among the 69 held-out frames in which the car moves faster than 2\,m/s, the four-tick output brakes and the one-tick exit does not (outputs computed in batches over the held-out frames), we show those at the 1/6, 3/6 and 5/6 quantiles of the dataset index, plus one random held-out frame moving faster than 2\,m/s.
Perception changes little between tick counts (1--4\% of the BEV pixels), but lane markings degrade after one tick; the planned speed, which sets the brake decision, differs most.
Against the expert's decision (the same controller applied to the expert waypoints), the four-tick output is correct in three of the four frames.
In the second row it is the only output that slows down for the cyclist ahead, as the expert does ($v^{*}{=}2.7$ and 3.1\,m/s at 3.8\,m/s), while all exits plan 3.7--3.9\,m/s; in the first row it slows down although the expert keeps its speed.

\begin{figure*}[t]
\centering
\includegraphics[width=\linewidth,height=0.80\textheight,keepaspectratio]{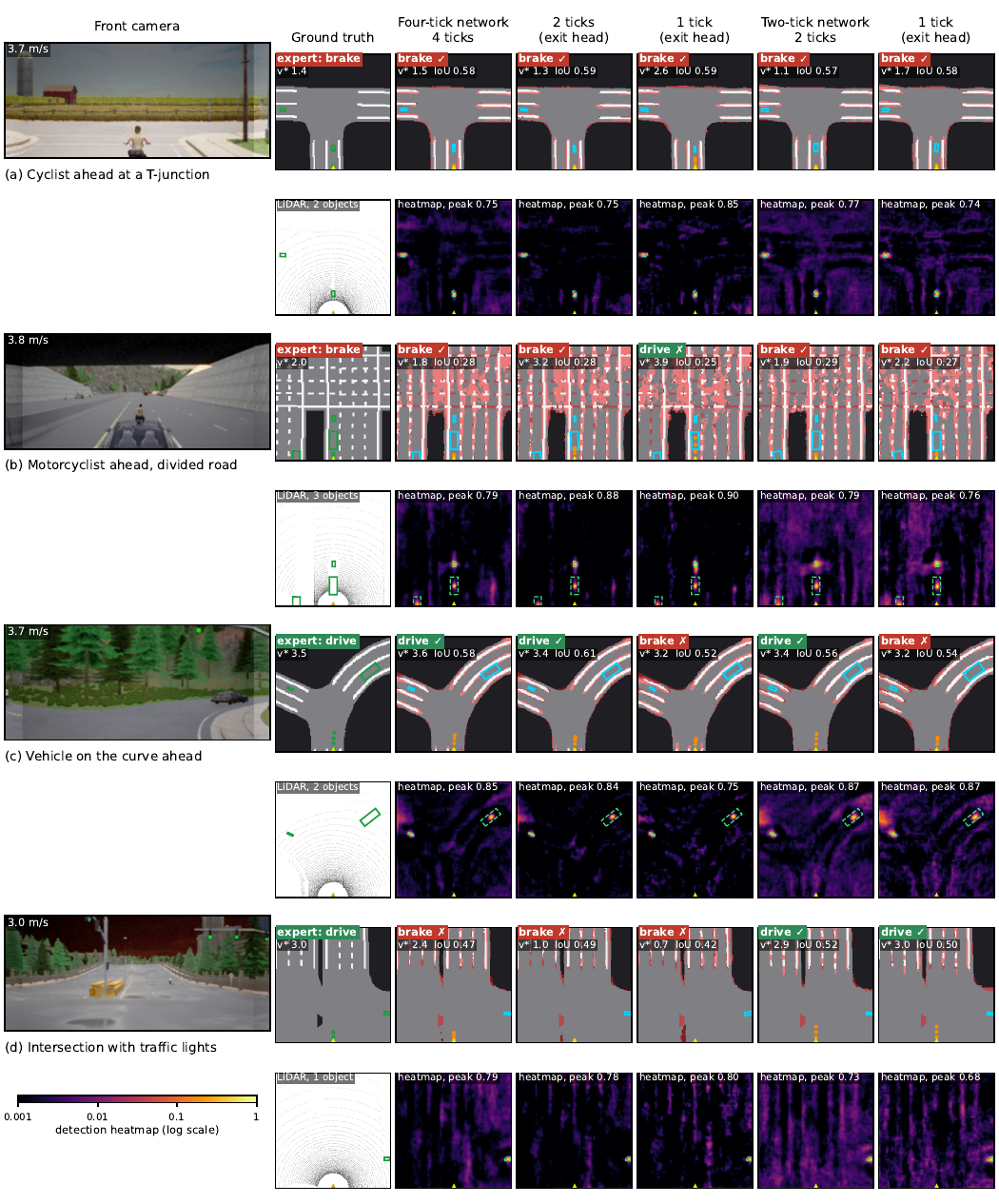}
\caption{\textbf{Largest disagreements after fewer ticks.} Same layout as \cref{fig:tick_vis}. Frames: daylight held-out frames (mean camera value $\geq 60$ of 255) with at least one ground-truth object, moving faster than 2\,m/s, with the largest difference between the planned speed of the four-tick network's one-tick exit and its four-tick output, one per route; deliberately selected worst cases of that exit.}
\label{fig:tick_vis_disagree}
\end{figure*}

\Cref{fig:tick_vis_disagree} shows the opposite end: daylight frames with at least one ground-truth object, moving faster than 2\,m/s, in which the planned speed of the four-tick network's one-tick exit differs most from its four-tick output (by 1.9--2.3\,m/s), one per route and excluding the frames of \cref{fig:tick_vis}.
These are worst cases of that exit, not representative frames.
In the first two rows the expert slows down for a cyclist or a motorcyclist ahead: every output brakes for the cyclist, but for the motorcyclist the one-tick exit of the four-tick network plans 3.9\,m/s and does not brake.
In the third row, with a vehicle on the curve ahead, both one-tick exits brake although the expert keeps its speed.
In the last row, at a signalised intersection, the four-tick network brakes after every tick count although the expert drives, while the two-tick network keeps its speed.
The detection heatmaps show that the relevant objects are already detected after one tick (the motorcyclist in the second row peaks at 0.90 after one tick and 0.79 after four), so the missed brake comes from the plan of the exit head, not from detection; the deployed rule, which continues when a detected object is close to the planned path, targets exactly such frames.
Across all eight frames, the two-tick network spreads more low probability over the scene than the four-tick network (summed heatmap 12--20 \vs 8--12).

\section{Route outcomes and blocking}
\label{sec:supp_blocking}
\Cref{tab:infractions} lists the infractions per km of all networks, including the released TransFuser checkpoint in our pipeline.

\begin{table}[t]
\centering
\scriptsize
\setlength{\tabcolsep}{2.6pt}
\begin{tabular}{@{}lcccccccc@{}}
\toprule
Infractions / km $\downarrow$ & Ped & Veh & Stat & Red & OR & Dev & TO & Block \\
\midrule
TransFuser~\cite{chitta2023transfuser} (ens., reported) & 0.03 & 2.45 & 0.07 & 0.16 & 0.04 & 0.00 & 0.06 & 0.10 \\
TransFuser, released (our pipeline) & 0.03 & 1.97 & 0.14 & 0.10 & 0.02 & 0.00 & 0.08 & 0.26 \\
Ours ($T{=}4$) & 0.04 & 1.58 & 0.19 & 0.08 & 0.06 & 0.00 & 0.10 & 0.26 \\
Ours + tube & 0.03 & 1.67 & 0.25 & 0.09 & 0.07 & 0.01 & 0.07 & 0.26 \\
\bottomrule
\end{tabular}
\caption{\textbf{Infractions per km} (mean over seeds) as in~\cite{chitta2023transfuser}; ens.: reported ensemble, released: the released checkpoint in our pipeline: collisions with pedestrians, vehicles, static objects; red lights; off-road (km per km, $\times$100); route deviations; timeouts; blocked.}
\label{tab:infractions}
\end{table}

About a third of all route runs end because the leaderboard stops a blocked agent (\cref{tab:supp_blocking}).
Such a route keeps an infraction score of 1.0 if nothing else happened before, which inflates the infraction score; this affects only \blTFourClean\% of the route runs of the fixed and \bltubeClean\% of the adaptive model, and without them their infraction scores are \blTFourISwo\ and \bltubeISwo.
\blSharedPct\% of the blocked route runs end at one of \blSharedSpots\ spots on \blSharedRoutes\ routes where at least two of our model variants block at the same place, which suggests scenario layouts that are hard for all our variants.
Infractions per km are robust to single outlier routes: without the route run with the most vehicle collisions, the fixed model has \blTFourVehWo\ instead of \blTFourVeh\ vehicle collisions per km, and \blTFourStatWo\ instead of \blTFourStat\ static collisions.

\begin{table}[t]
\centering
\footnotesize
\setlength{\tabcolsep}{2.5pt}
\begin{tabular}{@{}lcccccc@{}}
\toprule
 & Route & \multicolumn{3}{c}{Outcome (\%)} & Clean & IS w/o \\ \cmidrule(lr){3-5}
Model & runs & Compl. & Blocked & Other & blocks & clean bl. \\
\midrule
Fixed $T{=}4$ & 108 & 56 & 32 & 12 & 4\% & 0.54 (0.56) \\
Adaptive & 108 & 58 & 32 & 9 & 7\% & 0.51 (0.55) \\
Trained $T{=}2$ & 108 & 57 & 25 & 18 & 4\% & 0.51 (0.52) \\
\bottomrule
\end{tabular}
\caption{\textbf{Route outcomes.} Share of route runs that are completed, end blocked (the leaderboard stops a route after the agent has not moved for a while), or end otherwise (timeout, failure). A \emph{clean block} ends the route without any collision, red-light, stop-sign or off-road infraction and therefore keeps an infraction score of 1.0. Last column: mean infraction score without clean blocks (with them in parentheses). All three traffic seeds.}
\label{tab:supp_blocking}
\end{table}

\section{Latency}
\label{sec:supp_latency}
\ours needs $T{=}4$ ticks per frame, $K{=}2$ when the rule stops early.
On neuromorphic hardware with graded (integer) spikes, an I-LIF spike $s \in \{0,\dots,4\}$ is a single event; on hardware with binary spikes only, it becomes up to $D{=}4$ binary sub-ticks, \ie up to $TD{=}16$ binary ticks per frame (8 after an early exit), while the ternary and binary neurons of the transformers need one sub-tick per tick.
At the 10\,Hz control rate of our agent, a frame may take at most 100\,ms, so each binary tick must complete within 6.25\,ms, layers pipelined over ticks.
We do not measure latency on neuromorphic hardware; the GPU simulation of the SNN is not representative of it.

\section{Per-route results}
\label{sec:supp_routes}
\Cref{tab:supp_routes} lists the driving score of every route and run, and \cref{tab:paired} the paired comparison of the adaptive and the fixed model.

\begin{table*}[t]
\centering
\scriptsize
\setlength{\tabcolsep}{2.6pt}
\begin{tabular}{@{}rccccccccccccccc@{}}
\toprule
 & \multicolumn{3}{c}{Fixed $T{=}4$} & \multicolumn{3}{c}{Adaptive $T{=}4$} & \multicolumn{3}{c}{Exact bit shifts, $T{=}4$} & \multicolumn{3}{c}{Trained $T{=}2$, fixed} & \multicolumn{3}{c}{Trained $T{=}2$, adaptive} \\
\cmidrule(lr){2-4} \cmidrule(lr){5-7} \cmidrule(lr){8-10} \cmidrule(lr){11-13} \cmidrule(lr){14-16}
Route & s0 & s1 & s2 & s0 & s1 & s2 & s0 & s1 & s2 & s0 & s1 & s2 & s0 & s1 & s2 \\
\midrule
0 & 100 & 50 & 60 & 66 & 100 & 100 & 60 & 22 & 60 & 36 & 100 & 100 & 36 & 100 & 60 \\
1 & 22 & 50 & 100 & 60 & 20 & 98 & 95 & 98 & 100 & 2 & 60 & 60 & 60 & 20 & 36 \\
2 & 100 & 100 & 100 & 60 & 100 & 70 & 100 & 100 & 100 & 100 & 100 & 42 & 100 & 100 & 100 \\
3 & 52 & 57 & 7 & 74 & 32 & 32 & 100 & 60 & 60 & 74 & 82 & 13 & 85 & 100 & 22 \\
4 & 3 & 3 & 59 & 18 & 59 & 36 & 36 & 30 & 36 & 60 & 100 & 42 & 60 & 22 & 30 \\
5 & 100 & 100 & 100 & 100 & 36 & 100 & 100 & 100 & 100 & 100 & 100 & 100 & 100 & 100 & 42 \\
6 & 65 & 39 & 42 & 27 & 25 & 8 & 13 & 60 & 60 & 65 & 100 & 20 & 36 & 21 & 36 \\
7 & 25 & 30 & 25 & 15 & 37 & 42 & 19 & 39 & 23 & 25 & 1 & 25 & 25 & 8 & 42 \\
8 & 60 & 8 & 12 & 100 & 100 & 7 & 45 & 22 & 8 & 99 & 59 & 14 & 21 & 99 & 5 \\
9 & 100 & 14 & 14 & 34 & 5 & 34 & 60 & 42 & 34 & 99 & 59 & 22 & 59 & 91 & 68 \\
10 & 5 & 9 & 27 & 27 & 11 & 13 & 20 & 28 & 5 & 42 & 100 & 2 & 70 & 65 & 8 \\
11 & 100 & 100 & 55 & 70 & 36 & 97 & 99 & 60 & 27 & 100 & 3 & 22 & 42 & 6 & 21 \\
12 & 21 & 91 & 8 & 21 & 8 & 21 & 11 & 13 & 13 & 13 & 9 & 16 & 5 & 83 & 8 \\
13 & 70 & 27 & 15 & 23 & 10 & 17 & 70 & 22 & 20 & 15 & 2 & 70 & 4 & 1 & 10 \\
14 & 46 & 18 & 4 & 60 & 13 & 20 & 15 & 36 & 22 & 98 & 3 & 5 & 8 & 15 & 9 \\
15 & 100 & 100 & 100 & 42 & 60 & 100 & 36 & 94 & 100 & 91 & 90 & 91 & 9 & 100 & 91 \\
16 & 20 & 24 & 5 & 20 & 35 & 56 & 36 & 20 & 13 & 34 & 14 & 9 & 0 & 16 & 2 \\
17 & 63 & 52 & 40 & 48 & 61 & 57 & 100 & 35 & 30 & 35 & 99 & 11 & 49 & 100 & 1 \\
18 & 36 & 47 & 62 & 36 & 2 & 48 & 28 & 60 & 78 & 55 & 54 & 51 & 23 & 20 & 33 \\
19 & 22 & 30 & 8 & 100 & 60 & 53 & 19 & 36 & 76 & 11 & 45 & 49 & 100 & 6 & 18 \\
20 & 3 & 41 & 6 & 4 & 4 & 74 & 41 & 5 & 77 & 0 & 6 & 28 & 18 & 6 & 27 \\
21 & 85 & 12 & 17 & 43 & 29 & 17 & 72 & 11 & 36 & 23 & 77 & 100 & 36 & 13 & 13 \\
22 & 100 & 46 & 22 & 36 & 36 & 60 & 60 & 60 & 60 & 25 & 60 & 70 & 60 & 100 & 100 \\
23 & 36 & 36 & 100 & 25 & 34 & 22 & 50 & 50 & 36 & 77 & 65 & 45 & 60 & 60 & 22 \\
24 & 8 & 22 & 10 & 4 & 100 & 27 & 2 & 60 & 5 & 2 & 5 & 1 & 6 & 0 & 3 \\
25 & 36 & 13 & 13 & 100 & 34 & 29 & 13 & 3 & 3 & 18 & 5 & 22 & 100 & 36 & 21 \\
26 & 60 & 22 & 51 & 60 & 60 & 22 & 32 & 36 & 11 & 18 & 13 & 30 & 36 & 3 & 36 \\
27 & 39 & 33 & 38 & 60 & 5 & 22 & 5 & 36 & 22 & 36 & 100 & 60 & 22 & 36 & 13 \\
28 & 6 & 21 & 4 & 60 & 60 & 28 & 100 & 60 & 6 & 33 & 60 & 100 & 30 & 13 & 60 \\
29 & 100 & 100 & 98 & 100 & 100 & 60 & 22 & 100 & 100 & 96 & 60 & 100 & 100 & 36 & 4 \\
30 & 0 & 1 & 22 & 25 & 13 & 2 & 1 & 0 & 2 & 0 & 0 & 1 & 2 & 8 & 0 \\
31 & 100 & 100 & 100 & 100 & 50 & 15 & 100 & 100 & 100 & 100 & 100 & 22 & 100 & 70 & 100 \\
32 & 25 & 8 & 0 & 0 & 0 & 0 & 0 & 0 & 0 & 0 & 0 & 0 & 0 & 0 & 0 \\
33 & 0 & 0 & 0 & 0 & 0 & 6 & 0 & 6 & 1 & 2 & 0 & 0 & 0 & 0 & 1 \\
34 & 100 & 100 & 100 & 60 & 100 & 36 & 22 & 60 & 60 & 100 & 60 & 60 & 100 & 22 & 60 \\
35 & 13 & 60 & 36 & 22 & 100 & 100 & 70 & 42 & 70 & 60 & 100 & 60 & 36 & 60 & 60 \\
\midrule
Mean & 50.6 & 43.4 & 40.6 & 47.3 & 42.7 & 42.5 & 45.9 & 44.6 & 43.1 & 48.5 & 52.6 & 40.6 & 44.4 & 42.7 & 32.3 \\
\bottomrule
\end{tabular}
\caption{\textbf{Driving score per route} for the three CARLA traffic seeds (s0--s2). Adaptive $T{=}4$: frozen four-tick network, two-tick exit head, path tube; exact bit shifts: \cref{eq:shiftmax_scaled}, trained from scratch; trained $T{=}2$, adaptive: one-tick exit head and the same rule. Rounded to integers.}
\label{tab:supp_routes}
\end{table*}

\begin{table}[t]
\centering
\small
\setlength{\tabcolsep}{2.5pt}
\begin{tabular}{@{}llcccc@{}}
\toprule
Exponents & & $\Delta$ (tube $-$ base) & 95\% CI & Pairs & Seeds \\
\midrule
Fractional & DS & -0.7 & [-8.3, +7.1] & 108 & 3 \\
Fractional & RC & +2.8 & [-3.3, +8.8] & 108 & 3 \\
Fractional & IS & -0.013 & [-0.095, +0.073] & 108 & 3 \\
\bottomrule
\end{tabular}
\caption{\textbf{Paired comparison} of the adaptive and the fixed $T{=}4$ model on matched (route, traffic seed) runs. Confidence intervals from a route-cluster bootstrap (routes resampled, all seeds of a route kept together). With a margin of 5 DS, the adaptive model is non-inferior if the one-sided 95\% lower bound exceeds $-5$.}
\label{tab:paired}
\end{table}

\section{Gate and collision analysis}
\label{sec:supp_collisions}
\paragraph{Gate catch rate.}
We map the per-frame logs to the leaderboard's route records (the frame count matches 10\,Hz times the simulated duration for every route run) and evaluate the controller's brake condition $v^* < b(v)$ on the 2-tick and on the 4-tick plan in every frame.
\Cref{tab:gate_routes} reports two definitions of a critical frame: a \emph{brake flip}, in which only the 4-tick plan brakes, and the broader \emph{slow-down} of the offline calibration (\cref{tab:tube_sensitivity}), in which the 4-tick plan is at least 0.5\,m/s slower or stops.
An encounter is a maximal run of consecutive critical frames of one route run.
Of the missed brake-flip frames, \grMissNoDet\% have no detection at $K{=}2$ and \grMissOut\% have detections only outside the tube (\grMissOutNear\% within 2\,m beyond the tube radius); \grMissFast\% occur at more than 2\,m/s.
Never-caught brake-flip encounters are short: the \grFlipNever\ encounters (\grFlipNeverPct\%) are mostly single frames, and the \grFlipNeverThree\ of three frames or more are spread over \grFlipNeverThreeRuns\ route runs.

\begin{table}[t]
\centering
\small
\setlength{\tabcolsep}{3pt}
\begin{tabular}{@{}lcc@{}}
\toprule
& Brake flip & Slow-down \\
\midrule
Critical frames & 48{,}797 & 65{,}244 \\
\quad share of all frames & 5.3\% & 7.0\% \\
Caught (4 ticks run) & 97.9\% & 96.2\% \\
Route runs with a miss & 103/108 & 107/108 \\
Misses in worst 5 runs & 18\% & 17\% \\
Encounters & 25{,}260 & 26{,}668 \\
\quad caught on first frame & 97.5\% & 95.7\% \\
\quad never caught & 501 (2.0\%) & 959 (3.6\%) \\
\quad never caught, $\ge$3 frames & 25 (20 runs) & 95 (52 runs) \\
\bottomrule
\end{tabular}
\caption{\textbf{What the gate catches in closed loop} (108 finished route runs of the adaptive model, traffic seeds 0, 1, 2; every frame logs both plans). Brake flip: only the 4-tick plan makes the controller brake. Slow-down: the offline definition of \cref{tab:tube_sensitivity} (the 4-tick plan is $\ge$0.5\,m/s slower or stops while the 2-tick plan does not). An encounter is a maximal run of consecutive critical frames (10\,Hz).}
\label{tab:gate_routes}
\end{table}

\paragraph{Motion-aware tube.}
The rule measures the distance between the planned waypoints and the current positions of the detected objects.
To test whether object motion matters, we replay all logged frames with an additional dynamic tube: each detection is associated with the nearest detection 0.3\,s earlier (within 3\,m, after compensating the ego translation; the ego rotation is not logged), and its position is extrapolated with the resulting velocity to the time of each waypoint (0.5\,s apart).
This would raise the share of frames at four ticks from \mtFireDef\% to \mtFireMot\% (\mtEDef\ to \mtEMot\,mJ) and the catch rate from \mtCatchDef\% to \mtCatchMot\%, \ie recover \mtRecovered\% of the missed critical frames: most misses are caused by objects that are not detected after two ticks or are far from the path, not by object motion.
The replay keeps the logged trajectories, so it does not show how the drive would change.

\paragraph{Offline and closed-loop misses.}
Offline, the default rule misses 25\% of the slow-down frames but only 4.9\% of the brake flips (\cref{tab:tube_sensitivity}); in closed loop, it misses 3.9\% and 2.2\%.
The margin term targets the controller's brake switch, so brake flips are caught in both settings, whereas a slow-down without a brake flip is caught only if the tube fires.
In closed loop, the tube fires far more often (four ticks on 38\% \vs 24\% of the frames), because the model's own drives meet other road users more often and closer than the expert's.
A missed slow-down means that the car keeps more throttle for that frame than with four ticks; it does not change the brake decision.

\paragraph{Collisions.}
The leaderboard reports the position of each collision.
We project it onto the route and match it to the frame at which the integrated logged speed reaches that point, and refine the frame by the largest speed drop nearby (confirmed by a speed drop in about three quarters of the cases).
Collisions of one route run whose impact frames lie within 2\,s are merged into one impact.
For the 2\,s before each impact, we classify it, in this order, as RULE if there was an early-exit frame on which only the 4-tick plan would brake; otherwise, for a vehicle impact, as NO-DET if no detected box centre was within 8\,m during the preceding 1\,s, and as OUT if no detection was in the tube during the preceding 2\,s; and as OTHER in the remaining cases. These are detection-proximity categories, not tracking of the collision partner, and OTHER is not a test of plan agreement or of neither plan braking; impact times are reconstructed from the collision location along the route and the integrated speed.
\Cref{tab:gate_impacts} lists the route runs with more than six collisions separately: a descriptive grouping of dense-traffic route runs (routes 32 and 33 under two seeds) and one left turn through cross traffic (route 18, seed 1).
In these route runs, the rule had run all four ticks on 85--91\% of the frames before the impacts.
This classification describes the plans before each impact. It does not estimate how many collisions the fixed $T{=}4$ policy would have avoided: after the first frame in which the two policies act differently, their trajectories diverge, and the 4-tick policy's outcome on the same route run is never observed.
The fixed-$T{=}4$ runs on the same routes and seeds (\cref{tab:paired}) are the closed-loop counterpart of this question.

\begin{table}[t]
\centering
\small
\setlength{\tabcolsep}{2.2pt}
\begin{tabular}{@{}lccccc@{}}
\toprule
Route runs & Imp. & RULE & NO-DET & OUT & OTHER \\
\midrule
$\le$6 coll., all seeds & 124 & 5 & 23 & 4 & 92 \\
$>$6 coll. (dense), all seeds & 89 & 1 & 8 & 3 & 77 \\
All & 213 & 6 & 31 & 7 & 169 \\
\bottomrule
\end{tabular}
\caption{\textbf{Pre-impact classification} of the adaptive model's collisions (collisions of one route run within 2\,s merged into one impact). Categories in this order: RULE, an early-exit frame in the preceding 2\,s on which only the 4-tick plan would brake; NO-DET, otherwise, for a vehicle impact, no detected box centre within 8\,m during the preceding 1\,s; OUT, otherwise, for a vehicle impact, no detection in the tube during the preceding 2\,s; OTHER, the remaining cases (not a test of plan agreement). These are detection-proximity categories, not tracking of the collision partner; impact times are reconstructed. Route runs with more than 6 collisions are listed separately as a descriptive grouping. The classification describes decisions along the adaptive trajectory; it does not estimate how many collisions continued inference would have prevented.}
\label{tab:gate_impacts}
\end{table}

\end{document}